\documentclass{article}
\usepackage{arxiv}

\usepackage[utf8]{inputenc}
\usepackage[T1]{fontenc}
\usepackage{microtype}
\usepackage{inconsolata}
\usepackage{xcolor}

\usepackage{amsmath,amssymb,amsfonts,mathtools}
\usepackage{amsthm}

\usepackage{booktabs}
\usepackage{tabularx}
\usepackage{longtable}
\usepackage{array}
\usepackage{graphicx}
\usepackage{xcolor}
\usepackage{enumitem}
\usepackage{listings}

\usepackage{tikz}
\usetikzlibrary{arrows.meta,calc,shapes}

\usepackage{pgfplots}
\usepgfplotslibrary{groupplots}
\pgfplotsset{compat=1.18}

\usepackage[round,authoryear]{natbib}
\usepackage{url}
\usepackage{hyperref}

\definecolor{linkblue}{RGB}{35,75,120}

\hypersetup{
  colorlinks=true,
  linkcolor=linkblue,
  citecolor=linkblue,
  urlcolor=linkblue,
  pdftitle={Learning Reusable Partial-Order Skills from Agent Traces},
  pdfauthor={Dongqing Li, Geoff K. Nicholls, Songqi Li,
             Jeong Lee, Zheqiao Cheng, You Luo, Quyu Kong}
}

\newcommand{\Aset}{\mathcal A}

\colorlet{rposOrange}{orange}
\newcommand{\vect}[1]{\boldsymbol{#1}}
\newcommand{\ind}{\mathbb I}

\newcommand{\Pred}{\operatorname{Pred}}
\newcommand{\sigmoid}{\operatorname{sigmoid}}

\newcommand{\RFS}{\mathrm{RFS}}

\newtheorem{proposition}{Proposition}

\theoremstyle{remark}

\usepackage{tcolorbox}
\tcbuselibrary{skins,breakable}
\usepackage{listings}
\usepackage{enumitem}

\tcbset{
  rpostrace/.style={
    enhanced jigsaw,
    breakable,
    sharp corners,
    boxrule=0pt,
    frame hidden,
    colback=white,
    colbacktitle=white,
    coltitle=black!78,
    borderline west={0.7pt}{0pt}{black!20},
    boxsep=0pt,
    left=8pt,right=5pt,top=2pt,bottom=4pt,
    toptitle=3pt,bottomtitle=3pt,
    before skip=5pt,after skip=3pt,
    fonttitle=\small\sffamily\bfseries,
    fontupper=\small,
    before upper={%
      \setlength{\parindent}{0pt}%
      \setlength{\parskip}{3pt}%
      \setlist[itemize]{leftmargin=1.4em,itemsep=2pt,topsep=3pt,parsep=0pt}%
      \setlist[enumerate]{leftmargin=1.6em,itemsep=2pt,topsep=3pt,parsep=0pt}%
      \clubpenalty=10000\widowpenalty=10000
      \raggedright
    },
    pad at break*=2pt,
    lines before break=6
  }
}

\newtcolorbox{RawEvent}[3][]{
  rpostrace,
  title={\makebox[2.0em][l]{\texttt{#2}}#3},
  title after break={\makebox[2.0em][l]{\texttt{#2}}#3\quad\textnormal{(continued)}},
  #1
}

\lstnewenvironment{RawCode}{%
  \lstset{
    language={},
    basicstyle=\ttfamily\footnotesize,
    columns=fullflexible,
    keepspaces=true,
    showstringspaces=false,
    showspaces=false,
    showtabs=false,
    breaklines=true,
    breakatwhitespace=false,
    breakindent=1em,
    aboveskip=0pt,
    belowskip=0pt,
    frame=none,
    numbers=none,
    tabsize=2,
    upquote=true,
    escapeinside={(*@}{@*)}
  }%
}{}

\renewcommand{\shorttitle}{Reusable Partial-Order Skills}
\renewcommand{\headeright}{Preprint}
\renewcommand{\undertitle}{Preprint}

\title{%
  \normalfont\LARGE\bfseries
  Learning Reusable Partial-Order Skills\\
  from Agent Traces
}

\author{%
  Dongqing Li\textsuperscript{1}\thanks{%
    Corresponding author:
    \href{mailto:dongqing.li@kellogg.ox.ac.uk}
         {\texttt{dongqing.li@kellogg.ox.ac.uk}}.}
  \quad
  Geoff K. Nicholls\textsuperscript{1}
  \quad
  Songqi Li\textsuperscript{1}
  \quad
  Jeong Lee\textsuperscript{2}
  \\[0.5em]
  Zheqiao Cheng\textsuperscript{3}
  \quad
  You Luo\textsuperscript{4}
  \quad
  Quyu Kong\textsuperscript{5}
  \\[1em]
  {\normalfont\small
    \textsuperscript{1}University of Oxford}
  \\
  {\normalfont\small
    \textsuperscript{2}University of Auckland}
  \\
  {\normalfont\small
    \textsuperscript{3}Zhejiang University}
  \\
  {\normalfont\small
    \textsuperscript{4}University College London,
    University of London}
  \\
  {\normalfont\small
    \textsuperscript{5}Alibaba Group}
}

\date{}

\begin{document}
\maketitle
% ---- BEGIN sections/00_abstract.tex ----
\begin{abstract}
Agent traces are sequential, but the procedures they record may allow alternative action orders, repetition, and repair. We introduce Reusable Partial-Order Skills (RPOS), a probabilistic model that jointly infers skill boundaries, assignments, and shared precedence constraints from action-labelled traces. The action dictionary, number of skills, are specified in advance; skill decompositions and partial orders are inferred. Each skill instance tracks the validity of action outputs, modelling repetition and repair without adding cycles to its shared graph. Semi-Markov dynamic programming sums exactly over admissible segmentations and skill assignments to evaluate structural proposals. Experiments on synthetic data show improved recovery and prediction in the completed runs. On coverage-controlled TaskBench simulations,  RPOS predicts unseen valid action orderings better than the tested total-order and sequence models. On $\tau^3$-Retail, RPOS learns
an explicit library of partial-order skills and transitions between
them, making within-skill precedence relations and between-skill transitions transparent. Finally, on 120 paired synthetic Retail tasks, an executor combining the learned library before evaluation reduces online token
use by $86.97\%$ relative to a stepwise agent while meeting a prespecified non-inferiority margin for strict task success.
\end{abstract}

\section{Introduction}
\label{sec:introduction}

Each agent trace records one action sequence, not every ordering a procedure allows. Independent actions may appear in different orders, and earlier actions  may be repeated when their results need revision. Treating every observed ordering as a dependency therefore obscures this flexibility; representing each repetition as a separate step obscures what is shared across executions.

Explicit procedural structure can support parallel tool calls and reduce redundant model prompting~\citep{kim2024llmCompILEr,xu2023rewoo}.
Learning that structure from traces requires identifying both the procedures and their boundaries. CompILE and BUDS discover reusable segments~\citep{kipf2019compile,zhu2022buds}, whereas BPOP infers precedence over fixed action occurrences~\citep{li2026bpop}. We study the joint problem: discovering skill instances and the partial orders shared by them.

\begin{figure*}[t]
    \centering
    \includegraphics[width=\textwidth,height=0.2\textheight]{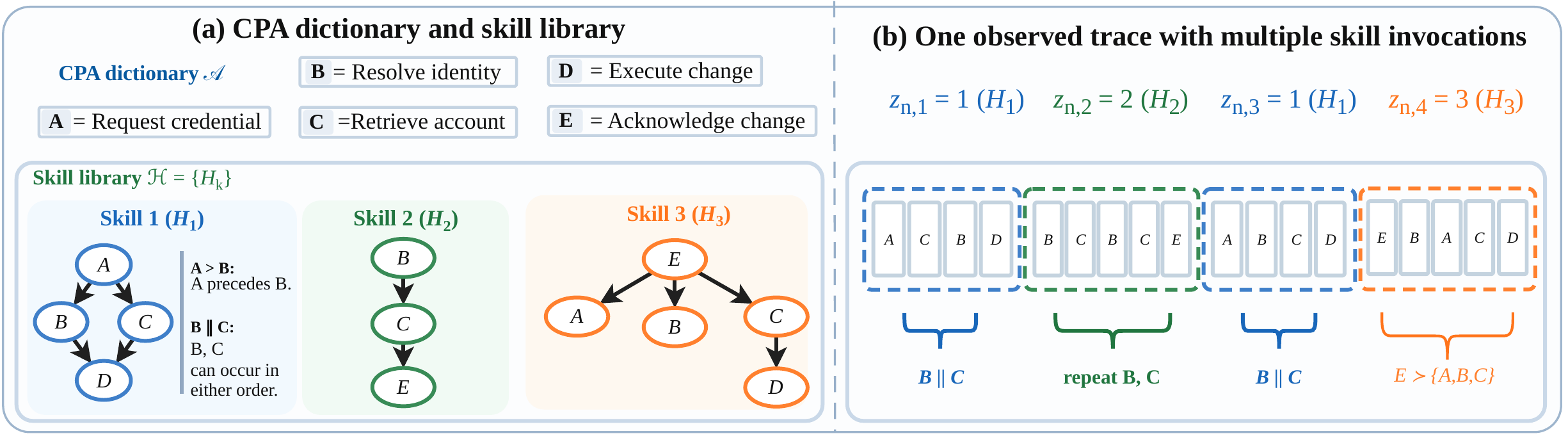}
    \caption{
    \textbf{From sequential traces to reusable partial-order skills.}
    \textbf{(a)} A fixed CPA dictionary and a library of reusable partial-order skills; for example,
    \(B \parallel C\) in \(H_1\).
    \textbf{(b)} One observed trace with four skill invocations, illustrating
    repeated skill use, alternative valid orders, and repeated actions.
    }
    \label{fig:rpos-concept}
\end{figure*}

We introduce \emph{Reusable Partial Order Skills} (RPOS), a probabilistic model of skill structure and execution. RPOS represents each trace as a sequence of contiguous skill instances. Each instance uses a reusable partial order whose nodes are canonical procedural action (CPA) labels. Its validity state records which action outputs remain usable. Repeating an upstream action can invalidate downstream outputs, allowing repair without introducing graph cycles. The action dictionary and model settings are specified in advance, but skill
boundaries, assignments, ordering constraints, and transitions are learned. Figure~\ref{fig:rpos-concept} distinguishes skill reuse from within-instance repetition: two instances reuse $H_1$ with different orders of $B$ and $C$, while the $H_2$ instance repeats actions.

Inference is challenging because segmentation and skill structure are coupled in the posterior: a proposed graph may fit a trace under a different skill path than the one currently sampled. We therefore use a semi-Markov recursion to sum over paths when scoring structural proposals ~\citep{sarawagi2004semimarkov,yu2010hsmm}. The same recursion supports exact conditional path sampling. Each path-marginal structural update is followed by a conditional path redraw, forming a partially collapsed transition. A differentiable relaxation provides an alternative point-estimation approach.

\paragraph{Contributions.}
\textbf{(i) Representation:} a recurrent segmental model that jointly
learns skill boundaries, assignments, transitions, and reusable partial
orders with repetition and repair.
\textbf{(ii) Inference:} exact conditional path inference and
path-marginal structural updates using semi-Markov dynamic programming.
\textbf{(iii) Evaluation:} Studies of joint recovery and
prediction on unseen skill compositions and action orderings, plus
a Retail execution study combining the learned library.

\section{Related Work}
\label{sec:related_work}

\paragraph{Bayesian partial-order inference.}
Latent-coordinate Bayesian models infer partial orders from noisy
rankings \citep{nicholls2025partialorders}. BPOP models agent traces
with a frontier-based likelihood and represents repeated actions as
distinct occurrences; its differentiable extension relaxes precedence
and frontier constraints \citep{li2026bpop,li2026differentiable}.
Hierarchical partial-order models share structure across groups and
allow latent clustering \citep{li2026hpo}. RPOS instead jointly
infers a library of partial-order skills over CPA labels, instance
boundaries and assignments within each trace, and transitions between
instances. Repeated occurrences of an action reuse the same node
within a skill, while instances of that skill share its partial-order
template. The action dictionary, action supports, and number of
skill types are specified in advance.

\paragraph{Process and task-graph discovery.}
Partially ordered macro-operator learning, workflow mining, and
frequent-episode discovery learn procedural structure and recurring local
patterns
\citep{mooney1988generalizing,vanderaalst2004workflow,leemans2015episodes}.
Partial-order process mining also represents concurrency and
uncertainty in observed event order \citep{leemans2023partialorder}. POWL combines partial orders with choice and loops in hierarchical
workflow models, with automated discovery methods
\citep{kourani2023powl,kourani2025discovering}.
Neural Task Graphs support transfer through graph-based task
representations \citep{huang2019neural}, while differentiable task-graph learning estimates
procedural dependencies from action sequences
\citep{seminara2024differentiable}.
RPOS focuses on a joint probabilistic decomposition of traces:
local orders form a shared skill library, while latent boundaries,
assignments, and transitions explain how its instances compose.

\paragraph{Reusable skills and agent workflows.}
CompILE learns latent boundaries and reusable codes, while BUDS
discovers sensorimotor skills from unsegmented demonstrations
\citep{kipf2019compile,zhu2022buds}; DreamCoder learns
program abstractions shared across tasks \citep{ellis2021dreamcoder}.
For agents, Agent Workflow Memory induces reusable
workflows, whereas Agent Skill Induction (ASI) induces and tests executable skill
programs \citep{wang2025awm,wang2025asi}.
TraceCompiler uses argument-provenance evidence to compile clusters
of agent traces into executable workflows
\citep{elyadouni2026traceCompILEr}. RPOS fits labelled sequences rather than inferring executable argument bindings.

\paragraph{Segmental and marginalized inference.}
Semi-Markov conditional random fields and hidden semi-Markov models
provide dynamic programs over labelled, variable-length segments
\citep{sarawagi2004semimarkov,yu2010hsmm,johnson2013hdphsmm}.
Partially collapsed MCMC integrates out selected latent variables,
with validity depending on the ordering of marginal and conditional
updates \citep{vandyk2008partially,vandyk2015mhpcg}.
RPOS specializes established segmental inference to its recurrent partial-order likelihood and uses the resulting path sum to evaluate structural proposals. In our sampler, each marginal MH attempt, accepted or rejected, is followed by an FFBS path redraw before subsequent
path-conditioned updates.
\section{A Segmental Model of Reusable Partial-Order Skills}
\label{sec:model}
Let $\mathcal X=\{\vect x^{(n)}\}_{n=1}^N$ contain action-labelled traces,
where $\vect x^{(n)}=(x^{(n)}_1,\ldots,x^{(n)}_{J_n})\in\Aset^{J_n}$
and $J_n$ counts action occurrences. Labels may repeat. We model each trace
as contiguous, variable-length skill instances, each assigned to one of $K$
shared partial-order skills. Instance boundaries, assignments, templates,
and transitions between instances are latent.

\paragraph{Canonical actions and skills}
\label{sec:action-interface}
For Retail, the CPA protocol of \citet{li2026cpa} converts raw traces into
labelled action occurrences. These annotations supply neither skill boundaries
nor dependency labels. Skill $k$ has a fixed action support
$\Aset_k\subseteq\Aset$, with one template node per supported label;
repeated occurrences reuse that node. In Retail, $\Aset_k=\Aset$ for every
skill. An instance need not execute every supported action.
The vocabulary, supports, and $K$ are fixed; instance boundaries,
assignments, and ordering constraints are inferred.
Appendix~\ref{app:cpa-methodology} describes sequence preparation.

\subsection{Reusable partial-order skills}
\label{sec:reusable-posets}

Following the latent-variable partial-order construction of
\citet{nicholls2025partialorders}, we associate each skill $k$
with a utility matrix $U_k \in \mathbb{R}^{m_k \times d}$,
where $m_k=|A_k|$ and rows are indexed by CPA labels in $A_k$.
The rows induce a strict partial order $H_k=h(U_k)$ through
coordinatewise dominance:
\begin{equation}
  r\succ_{H_k}s
  \quad\Longleftrightarrow\quad
  U_{k,rj}>U_{k,sj}
  \quad\text{for all }j=1,\ldots,d.
  \label{eq:product-order}
\end{equation}
Here, $r\succ_{H_k}s$ means that action $r$ precedes action $s$. Two distinct actions are incomparable when neither utility vector strictly dominates the other in every coordinate.  
Each utility row has prior
\begin{equation}
  \vect U_{k,r}\mid\rho
  \sim\mathcal N_d(\vect 0,\Sigma_\rho),
  \qquad
  \Sigma_\rho=(1-\rho)I_d+\rho\vect 1\vect 1^\top.
\label{eq:u-prior}
\end{equation}

The partial order $H_k$ specifies each action's predecessors; the current validity of their outputs determines its frontier compatibility. The partial-order skill remains fixed during an instance, while the validity state changes . When $\epsilon>0$, uniform noise allows actions
outside the current frontier. At fixed remaining parameters, utility matrices that induce the same partial order have identical
likelihoods, so inference concerns shared orders rather than unique utility coordinates.

\subsection{Recurrent execution within a skill instance}
\label{sec:recurrent-execution}

Repeated actions update an instance's execution state without adding
nodes or cycles to its shared partial-order template
(Figure~\ref{fig:recurrent}). A contiguous block
$x^{(n)}_{a:b}=(x^{(n)}_a,\ldots,x^{(n)}_b)$ assigned to skill $k$
forms an instance of length $T=b-a+1$. For $u=1,\ldots,T$, let
$y_u=x^{(n)}_{a+u-1}$ denote the observed CPA label at position $u$
within the instance.
\paragraph{Validity state.}
$\vect q_u=(q_u(r))_{r\in\Aset_k}\in[0,1]^{m_k}$, starting from
$\vect q_0=\vect0$. The value $q_u(r)$ represents the validity of action
$r$'s output under the model, from zero (no valid output) to one (fully valid). The state is computed from the action history, not observed from the environment or sampled separately.

Write $r\succ_{H_k}s$ when $r$ precedes $s$, let $\ind[\cdot]$ be the indicator function. After executing $y_u$, the state is
\begin{equation}
q_u(r)
=
\ind[r=y_u]
+
\ind[r\neq y_u]\,
q_{u-1}(r)
\left[1-\ind[y_u\succ_{H_k}r]\sigmoid(\omega)\right].
\label{eq:q-update}
\end{equation}

, where $\sigmoid(\omega)=(1+\exp(-\omega))^{-1}$ and $\omega\in\mathbb R$ controls the strength of invalidation. Executing an action sets its own validity to one and multiplies each downstream action's validity by $1-\sigmoid(\omega)$.

\paragraph{Next-action distribution.}

For each action $r\in\Aset_k$, let
$\Pred_{H_k}(r)=\{s\in\Aset_k:s\succ_{H_k}r\}$
include all predecessors. Its frontier
compatibility is
$F_u(r)=\prod_{s\in\Pred_{H_k}(r)}q_{u-1}(s)$. The progress score $Q_u(r)$ measures how many actions $r$ precedes,
discounting those whose outputs are already valid. The disruption score
$C_u^{\mathrm{back}}(r)$ measures how much downstream validity
executing $r$ removes:

\[
Q_u(r)=\log\!\left[
1+\sum_{s:\,r\succ_{H_k}s}\bigl(1-q_{u-1}(s)\bigr)
\right],
\qquad
C_u^{\mathrm{back}}(r)=
\sigmoid(\omega)\sum_{s:\,r\succ_{H_k}s}q_{u-1}(s).
\]
For nonnegative $\beta$, $\lambda_{\mathrm{rep}}$, and
$\lambda_{\mathrm{back}}$, the unnormalized choice weight is
\begin{equation}
W_u(r)=F_u(r)\exp\!\left\{
\beta Q_u(r)
-\lambda_{\mathrm{rep}}q_{u-1}(r)
-\lambda_{\mathrm{back}}C_u^{\mathrm{back}}(r)
\right\}.
\label{eq:recurrent-weight}
\end{equation}
The three terms respectively reward progress ($Q_u$), penalize repeating an action whose output remains valid ($q_{u-1}$), and penalize disruption to downstream outputs ($C_u^{\mathrm{back}}$). We collect the execution parameters as $\vartheta=(\beta,\omega,\lambda_{\mathrm{rep}},\lambda_{\mathrm{back}})$. Let $y_{<u}=(y_1,\ldots,y_{u-1})$ denote the preceding action occurrences. The next-action distribution combines the normalized weights with uniform noise where $\epsilon\in[0,1]$ is the noise-mixture weight.
\begin{equation}
  p_{\RFS}(y_u=r\mid y_{<u},H_k,\vartheta,\epsilon)
  =
  (1-\epsilon)
  \frac{W_u(r)}{\sum_{s\in\Aset_k}W_u(s)}
  +\frac{\epsilon}{m_k},
  \label{eq:rfs}
\end{equation}
 When $\epsilon>0$, every action has positive probability, including actions with zero frontier compatibility.

\paragraph{Block likelihood.}
Starting from $\vect q_0=\vect 0$ and updating the state after each occurrence gives
\begin{equation}
  e_{n,k}(a,b)
  =
  \prod_{u=1}^{T}
  p_{\RFS}(y_u\mid y_{<u},H_k,\vartheta,\epsilon).
  \label{eq:block-likelihood}
\end{equation}
We set $e_{n,k}(a,b)=0$ if any label in the block lies outside $\Aset_k$. Appendix~\ref{app:recurrent-example}  describes its connection to the static frontier model, and works through Figure~\ref{fig:recurrent}.

\subsection{Segmental skill dynamics}
\label{sec:segmental-dynamics}

Let \(S_n=(0=s_{n0}<s_{n1}<\cdots<s_{nL_n}=J_n)\) denote a
duration-constrained segmentation of trace \(n\), where \(L_n\) is the
number of skill instances (segments) and \(z_{n\ell}\in\{1,\ldots,K\}\)
is the skill label assigned to segment \(\ell\).
Let \(P=(P_{hk})_{h,k=1}^{K}\) be a row-stochastic skill transition
matrix with the no-self-transition constraint \(P_{kk}=0\), which requires $K\geq2$. This is a modelling restriction: each instance resets its validity state, so merging adjacent same-type instances generally changes the likelihood.  The single-skill TaskBench experiments instead condition on one complete instance and do not use an inter-skill transition matrix. Let
\(\Theta=(U,\vartheta,\pi,P,\rho)\), and \(\phi\) collect the model specification, including \(\delta_B\), \(\epsilon\), the
action supports, and the duration constraints.
The model factorizes as
\begin{equation}
\begin{aligned}
  p(\vect x^{(n)},S_n,z_n\mid J_n,\Theta,\phi)
  ={}&p(S_n\mid J_n,\delta_B)\,\pi_{z_{n1}} \times\prod_{\ell=2}^{L_n}
    P_{z_{n,\ell-1},z_{n\ell}}
  \prod_{\ell=1}^{L_n}
    e_{n,z_{n\ell}}(s_{n,\ell-1}+1,s_{n\ell}).
\end{aligned}
\label{eq:segmental-trace-model-short}
\end{equation}
The initial distribution $\pi$ and transition matrix $P$ govern
successive skill instances, not individual actions.
Within-instance repetition and non-adjacent skill reuse remain
allowed. The normalized segmentation prior is specified in
Appendix~\ref{app:model-specification}.

\paragraph{Joint model.}
For $\mathcal X=\{\vect x^{(n)}\}_{n=1}^{N}$, let
$S=(S_1,\ldots,S_N)$, $z=(z_1,\ldots,z_N)$, and
$\vect J=(J_1,\ldots,J_N)$. The joint density is
\begin{equation}
\begin{aligned}
  p(\mathcal X,S,z,\Theta\mid\vect J,\phi)
  ={}&p(U\mid\rho)\,p(\vartheta)\,p(\pi)\,p(P)  p(\rho) \times\prod_{n=1}^{N}
    p(\vect x^{(n)},S_n,z_n\mid J_n,\Theta,\phi).
\end{aligned}
\label{eq:joint-model}
\end{equation}
Fixed coordinates of $\vartheta$ are conditioned on and their prior
factors omitted. The likelihood couples shared structures with labelled paths:
a proposed structure may explain a trace better under an alternative
segmentation and assignment than under the current one.
This motivates the path-marginal structural updates in
Section~\ref{sec:inference}. Skill-label exchangeability is restricted
to permutations preserving the fixed action supports and
slot-specific priors.

\section{Posterior Inference}
\label{sec:inference}

We jointly infer the trace-specific skill boundaries and assignments
$(S,z)$ and the shared skill structures $U$. A complete choice of
boundaries and skill labels defines a \emph{labelled path}. For fixed
global parameters, a semi-Markov forward recursion sums the weights
of all admissible paths, using recurrent partial-order likelihoods
to score candidate blocks
\citep{ostendorf1996segment,yu2010hsmm}.

\begin{figure}[t]
  \centering
  % Required preamble:
% \usepackage{amsmath,amssymb,tikz}
% \usetikzlibrary{arrows.meta,calc}

\begingroup

\definecolor{rposInk}{HTML}{202C39}
\definecolor{rposSoft}{HTML}{56616D}
\definecolor{rposRule}{HTML}{CED6DC}
\definecolor{rposBlue}{HTML}{2E6FA7}
\definecolor{rposGreen}{HTML}{25846B}
\definecolor{rposOrange}{HTML}{BA681F}
\definecolor{rposEdit}{HTML}{913D67}
\definecolor{rposPaper}{HTML}{F5F7F9}

\tikzset{
  heading/.style={
    anchor=west,
    text=rposInk,
    font=\fontsize{9.2}{10.8}\selectfont\bfseries,
    inner sep=0pt
  },
  body/.style={
    text=rposInk,
    font=\fontsize{8.2}{9.6}\selectfont,
    align=center,
    inner sep=0pt
  },
  note/.style={
    text=rposSoft,
    font=\fontsize{7.7}{9.1}\selectfont,
    align=center,
    inner sep=0pt
  },
  role/.style={
    circle,
    minimum size=3.45mm,
    inner sep=0pt,
    fill=white,
    line width=.65pt,
    font=\fontsize{8.1}{9.4}\selectfont,
    text=rposInk
  },
  edge/.style={
    line width=.65pt,
    -{Stealth[length=1.10mm,width=.82mm]},
    shorten <=.3pt,
    shorten >=.3pt,
    line cap=round
  },
  flow/.style={
    draw=rposSoft,
    line width=.62pt,
    -{Stealth[length=1.30mm,width=.95mm]},
    line cap=round
  },
  rule/.style={
    draw=rposRule,
    line width=.45pt
  },
  sep/.style={
    draw=rposRule,
    line width=.40pt
  },
  alt/.style={
    draw=rposRule!88!rposSoft,
    line width=.42pt,
    line cap=round
  },
  dot/.style={
    circle,
    minimum size=.84mm,
    inner sep=0pt,
    fill=rposRule
  },
  pathmark/.style={
    circle,
    minimum size=1.40mm,
    inner sep=0pt,
    fill=white,
    line width=.78pt
  },
  bartext/.style={
    text=white,
    font=\fontsize{8.1}{9.4}\selectfont\bfseries,
    inner sep=0pt
  },
  action/.style={
    draw=rposInk!58,
    line width=.6pt,
    rounded corners=1.7pt,
    fill=rposPaper,
    minimum width=3.12cm,
    minimum height=.42cm
  },
  refresh/.style={
    draw=rposGreen!58,
    line width=.6pt,
    rounded corners=1.7pt,
    fill=rposGreen!4,
    minimum height=.42cm
  }
}

\begin{tikzpicture}[x=1cm,y=-1cm]

% =========================================================
% Tight crop: essentially no outer margin
% =========================================================

\path[use as bounding box] (.10,.46) rectangle (13.86,5.20);
\fill[white] (.10,.46) rectangle (13.86,5.20);

% Top rule + section separators
\draw[rule] (.14,.50)--(13.82,.50);
\draw[sep] (5.25,.72)--(5.25,4.49);
\draw[sep] (8.85,.72)--(8.85,4.49);

% =========================================================
% 1. Forward DP
% =========================================================

\node[heading] at (.18,.82) {Forward DP};

\draw[draw=rposBlue,line width=1.2pt]
(.18,1.06)--(.73,1.06);

\node[body] at (2.66,1.27) {%
  $\psi_{n,k}(a+1,b)$\\[-1pt]
  $=\kappa_{\delta_B}(a+1,b;J_n)e_{n,k}(a+1,b).$
};

\def\gridX{.96}
\def\gridW{.220}

\foreach \j in {0,4,9,13,18}{
  \node[note] at ({\gridX+\j*\gridW},1.65) {\j};
}

\node[note,anchor=east] at (.73,1.65) {$j$};
\node[note,anchor=east] at (.73,2.03) {start};

\node[body,anchor=east] at (.73,2.44) {$k=1$};
\node[body,anchor=east] at (.73,2.94) {$k=2$};
\node[body,anchor=east] at (.73,3.44) {$k=3$};

\foreach \kk/\yy in {1/2.44,2/2.94,3/3.44}{
  \draw[draw=rposRule!68,line width=.34pt]
    ({\gridX+\gridW},\yy) --
    ({\gridX+18*\gridW},\yy);
  \foreach \j in {1,...,18}{
    \node[dot] (d\j-\kk) at ({\gridX+\j*\gridW},\yy) {};
  }
}

\node[
  circle,
  fill=rposInk,
  minimum size=1.62mm,
  inner sep=0pt
] (dstart) at (\gridX,2.03) {};

% Alternative admissible paths
\draw[alt]
  (dstart)
  to[out=0,in=180] (d5-2)
  to[out=0,in=180] (d10-1)
  to[out=0,in=180] (d18-3);

\draw[alt]
  (dstart)
  to[out=0,in=180] (d4-3)
  to[out=0,in=180] (d9-1)
  to[out=0,in=180] (d13-2)
  to[out=0,in=180] (d18-1);

% Highlighted path
\draw[edge,rposBlue,line width=.88pt]
  (dstart) to[out=0,in=180] (d4-1);

\draw[edge,rposGreen,line width=.88pt]
  (d4-1) to[out=0,in=180] (d9-2);

\draw[edge,rposBlue,line width=.88pt]
  (d9-2) to[out=0,in=180] (d13-1);

\draw[edge,rposOrange,line width=.88pt]
  (d13-1) to[out=0,in=180] (d18-3);

% Explicit path marks (avoids arXiv foreach/color parsing issues)
\node[pathmark,draw=rposBlue]   at (d4-1)  {};
\node[pathmark,draw=rposGreen]  at (d9-2)  {};
\node[pathmark,draw=rposBlue]   at (d13-1) {};
\node[pathmark,draw=rposOrange] at (d18-3) {};

\node[body] (normaliser) at (2.66,3.98)
  {$Z_n(U)=\sum_k\alpha_n(J_n,k)$};

\node[note] at (2.66,4.28)
  {Sum over all admissible labelled paths.};

% =========================================================
% 2. Backward sampling
% =========================================================

\node[heading] at (5.46,.82) {Backward sampling};

\draw[draw=rposGreen,line width=1.2pt]
  (5.46,1.06)--(6.01,1.06);

\node[note,anchor=west] at (5.46,1.28)
  {Exact conditional FFBS};

\node[note] at (7.09,1.64)
  {skill labels $k$};

\def\sampleX{5.57}
\def\sampleW{.169}

% Explicit colored bars (avoids color names inside foreach variables)
\path[fill=rposBlue,rounded corners=1.2pt]
  ({\sampleX+0*\sampleW+.022},1.89)
  rectangle
  ({\sampleX+4*\sampleW-.022},2.32);
\node[bartext] at ({\sampleX+2*\sampleW},2.105) {$1$};

\path[fill=rposGreen,rounded corners=1.2pt]
  ({\sampleX+4*\sampleW+.022},1.89)
  rectangle
  ({\sampleX+9*\sampleW-.022},2.32);
\node[bartext] at ({\sampleX+6.5*\sampleW},2.105) {$2$};

\path[fill=rposBlue,rounded corners=1.2pt]
  ({\sampleX+9*\sampleW+.022},1.89)
  rectangle
  ({\sampleX+13*\sampleW-.022},2.32);
\node[bartext] at ({\sampleX+11*\sampleW},2.105) {$1$};

\path[fill=rposOrange,rounded corners=1.2pt]
  ({\sampleX+13*\sampleW+.022},1.89)
  rectangle
  ({\sampleX+18*\sampleW-.022},2.32);
\node[bartext] at ({\sampleX+15.5*\sampleW},2.105) {$3$};

\foreach \j in {0,4,9,13,18}{
  \draw[rule]
    ({\sampleX+\j*\sampleW},2.38) --
    ({\sampleX+\j*\sampleW},2.46);
  \node[note] at ({\sampleX+\j*\sampleW},2.64) {\j};
}

% Forward messages enter FFBS
\draw[flow] (5.36,2.10)--(5.52,2.10);

\node[note,anchor=east] at (5.30,2.10) {$\alpha_n$};

% Backward draw
\draw[flow] (8.62,3.01)--(5.60,3.01);

\node[note,fill=white,inner xsep=3pt]
  at (7.11,3.01) {backward draw};

\node[body] at (7.11,3.42)
  {Sample $(S_n,\mathbf z_n)$};

% =========================================================
% 3. Structural update (MH)
% =========================================================

\node[heading] at (9.03,.82)
  {Structural update (MH)};

\draw[draw=rposOrange,line width=1.2pt]
  (9.03,1.06)--(9.58,1.06);

\node[note,anchor=west] at (8.88,1.28)
  {Propose $U\to U'$.};

% Current structure h(U_3)
\node[note] at (9.80,1.61) {$h(U_3)$};

\node[role,draw=rposOrange] (oldE) at (9.80,1.99) {E};
\node[role,draw=rposOrange] (oldA) at (9.38,2.51) {A};
\node[role,draw=rposOrange] (oldB) at (9.80,2.51) {B};
\node[role,draw=rposOrange] (oldC) at (10.22,2.51) {C};
\node[role,draw=rposOrange] (oldD) at (10.22,3.03) {D};

\draw[edge,rposOrange] (oldE)--(oldA);
\draw[edge,rposOrange] (oldE)--(oldB);
\draw[edge,rposOrange] (oldE)--(oldC);
\draw[edge,rposOrange] (oldC)--(oldD);

% Proposal arrow
\draw[flow] (10.47,2.05)--(11.43,2.05);

% Proposed structure h(U'_3)
\node[note] at (12.12,1.61) {$h(U'_3)$};

\node[role,draw=rposOrange] (newE) at (12.12,1.99) {E};
\node[role,draw=rposOrange] (newA) at (11.70,2.51) {A};
\node[role,draw=rposOrange] (newB) at (12.12,2.51) {B};
\node[role,draw=rposOrange] (newC) at (12.54,2.51) {C};
\node[role,draw=rposOrange] (newD) at (12.54,3.03) {D};

\draw[edge,rposOrange] (newE)--(newA);
\draw[edge,rposOrange] (newE)--(newB);
\draw[edge,rposOrange] (newE)--(newC);
\draw[edge,rposOrange] (newC)--(newD);

% New relation in proposal
\draw[edge,rposEdit,line width=.88pt]
  (newB)--(newD);

\node[note,text=rposEdit] at (12.13,3.36)
  {add $B\succ D$};

% Path-marginal score
\node[body] at (11.34,3.73)
  {$\ell_{\mathrm{marg}}(U)=\sum_n\log Z_n(U)$};

\node[note] at (11.34,4.04)
  {Include prior and proposal ratios.};

\node[body,action] (accept) at (11.34,4.40)
  {MH accept / reject};

% =========================================================
% Marginal score connection
% =========================================================

\draw[flow]
  (normaliser.east) --
  (4.92,3.98) --
  (4.92,4.57) --
  (9.57,4.57) --
  (accept.west);

\node[note,fill=white,inner xsep=3pt]
  at (7.28,4.57) {marginal score};

% =========================================================
% FFBS refresh after MH
% =========================================================

\node[
  body,
  refresh,
  minimum width=8.20cm,
  font=\fontsize{7.9}{9.3}\selectfont
] (refresh) at (9.68,5.00)
{After every marginal MH attempt: refresh $(S,z)$ by FFBS.};

\draw[flow,draw=rposGreen]
  (accept.south)--(11.34,4.785);

\end{tikzpicture}

\endgroup
  \caption{\textbf{One forward dynamic program, two uses.}
  The forward recursion (left) supports exact conditional path sampling
  (middle) and path-marginal structural scoring (right).
  Paths are redrawn by FFBS after every marginal MH attempt,
  whether accepted or rejected.}
  \label{fig:rpos-inference}
\end{figure}
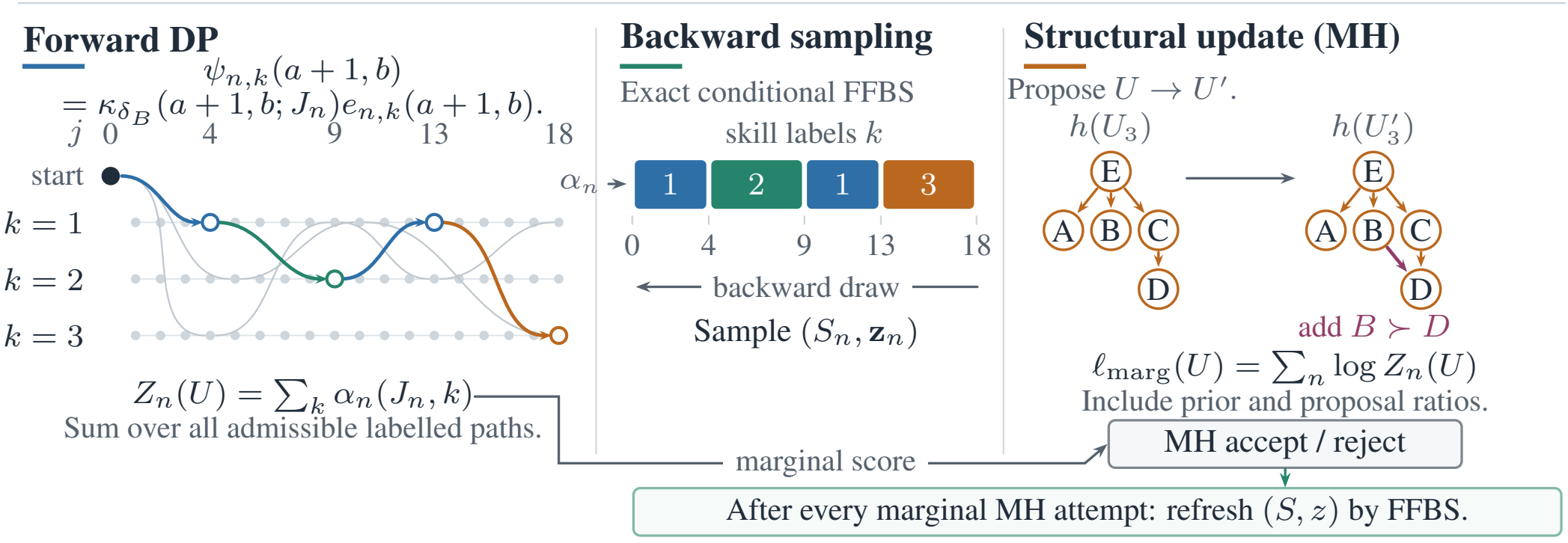

Figure~\ref{fig:rpos-inference} illustrates two uses of this computation.
The forward messages support exact conditional backward sampling of
the labelled paths
\citep{carter1994gibbs,fruhwirth1994data,johnson2013hdphsmm}.
The corresponding likelihood numerator also provides a path-marginal
score for structural proposals $U\rightarrow U'$. A proposed library
is therefore evaluated over alternative segmentations and assignments,
rather than only against the currently sampled path. After every
path-marginal Metropolis--Hastings (MH) attempt, whether accepted or
rejected, the paths are redrawn by forward-filtering backward-sampling
(FFBS) before subsequent path-conditioned updates.

\paragraph{Exact labelled-path inference.}
For fixed global parameters, each path in the left panel of
Figure~\ref{fig:rpos-inference} represents a possible segmentation
and skill assignment. An edge from boundary $a-1$ to $j$ labelled
by skill $k$ assigns the block $\vect x^{(n)}_{a:j}$ to that skill.
Its duration and emission factor is
\[
  \psi_{n,k}(a,j)
  =
  \kappa_{\delta_B}(a,j;J_n)\,e_{n,k}(a,j).
\]
Here $\kappa_{\delta_B}$ is the unnormalized duration factor
defined in Appendix~\ref{app:path-marginal}. Its product over
segments gives the numerator of the segmentation prior;
division by $C_{J_n}(\delta_B)$ provides the normalization.

Let $\mathcal I_j$ contain the admissible start positions for a block
ending at $j$. The forward message $\alpha_n(j,k)$ sums the
unnormalized weights of all paths covering positions $1{:}j$ and
ending in skill $k$:
\begin{equation}
  \alpha_n(j,k)
  =
  \sum_{a\in\mathcal I_j}
  \psi_{n,k}(a,j)
  \begin{cases}
    \pi_k, & a=1,\\[1mm]
    \displaystyle\sum_{h=1}^{K}
    \alpha_n(a-1,h)P_{hk}, & a>1,
  \end{cases}
  \qquad
  Z_n(U)=\sum_{k=1}^{K}\alpha_n(J_n,k).
  \label{eq:forward-main}
\end{equation}
Suppressing its dependence on
$(\pi,P,\delta_B,\vartheta,\epsilon)$, the normalized trace likelihood is
\[
p(\vect x^{(n)}\mid J_n,\Theta,\phi)=Z_n(U)/C_{J_n}(\delta_B).
\]
The segmentation normalizer $C_{J_n}(\delta_B)$ cancels in structural
acceptance ratios when only $U$ changes, but is retained in
predictive likelihoods. The middle panel illustrates backward sampling through the same
forward messages. Starting at the trace end, we sample successive
boundaries and skill labels to obtain an exact draw from
$
  p\!\left(
    S_n,z_n
    \mid
    \vect x^{(n)},U,\pi,P,\delta_B,\vartheta,\epsilon
  \right).
$
Exactness concerns
this conditional path distribution, not exploration
of the global parameters. For a structural proposal, we recompute the forward sum under the proposed utilities

\paragraph{Path-marginal structural inference.}
A proposed structure may fit the observations under a different segmentation but poorly under the current path. We therefore evaluate structural proposals using the path-marginal log-likelihood score
$
  \ell_{\mathrm{marg}}(U)
  =
  \sum_{n=1}^{N}\log Z_n(U)
  \label{eq:marginal-score}
$
The MH acceptance ratio (Appendix~\ref{app:path-marginal}) combines its change with the prior and proposal
ratios. After every attempt, accepted or rejected, FFBS redraws $(S,z)$
before subsequent path-conditioned updates. This partially collapsed
transition preserves the joint posterior under the stated update ordering
\citep{vandyk2008partially}.

\section{Experiments and Results}
\label{sec:experiments-results}

We evaluate RPOS on model-matched synthetic traces,
TaskBench-derived workflow simulations, and $\tau^3$-Retail traces.
Synthetic experiments test whether path marginalization improves
joint recovery and prediction, and whether learned skills predict
unseen combinations without retraining. TaskBench evaluates
partial-order recovery, recurrent prediction, and generalization
to unseen within-workflow orderings, treating each complete trace
as one known skill instance. Retail assesses held-out prediction,
source-skill reuse, and composition adaptation, alongside
qualitative analysis of the learned structures.

\paragraph{Baselines and metrics.}
We compare RPOS with SEQ-HSMM~\citep{johnson2013hdphsmm},
which models variable-length skill instances using within-skill
CPA transitions shared across instances, and CompILE-CPA+SM,
our adaptation of CompILE~\citep{kipf2019compile} to CPA sequences.
The latter learns a neural recognition model and code-specific
first-order block decoders, then uses a separate semi-Markov
model for prediction. Neither baseline explicitly represents
partial-order dependencies. We evaluate recovery using $F_1$
scores when ground truth is available and examine learned skills
qualitatively otherwise. Prediction and reuse are evaluated using
held-out and query negative log-likelihood (NLL) per CPA occurrence,
respectively. Definitions appear in
Appendix~\ref{sec:evaluation-metrics}.

 \subsection{Joint Recovery and Predictive Reuse on Synthetic Traces}
 \label{sec:joint-recovery}
 \label{sec:exp:setup}

\begin{figure}[t]
   \centering
  \includegraphics[width=\linewidth]{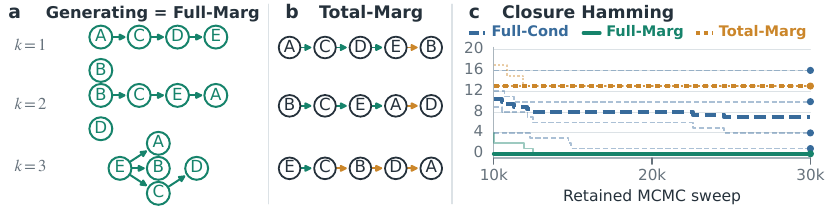}
  \caption{\textbf{Synthetic structure recovery.}
  (a) The generating library and the sampled \textsc{Full-Marg} libraries.
  (b) Total-order fit, adding 13 closure relations.
  (c) Four chains per method and their median: 4,000 draws per chain
  from sweeps 10k--30k. Predictive sampling is specified in 
 Appendix~\ref{app:differentiable-extension}.}
   \label{fig:structure-recovery}
 \end{figure}

\paragraph{Joint recovery.}
The model-matched corpora contain 100 training and 45 held-out traces from three skills over five labels, with $d=2$, trace lengths $\{24,32,40,48\}$, and segment widths 3--12. With execution parameters fixed, \textsc{Full-Cond} and \textsc{Full-Marg} target the same posterior, but score structural proposals against the current path or after summing over paths, respectively (Section~\ref{sec:inference}). In the four paired chains, every retained \textsc{Full-Marg} library matches truth up to label permutation; no \textsc{Full-Cond} library does (Figure~\ref{fig:structure-recovery}). Path marginalization lowers boundary Brier score from $0.098$ to $0.064$, co-skill Brier score from $0.1995$ to $0.1047$, and held-out NLL from $1.5444$ to $1.4591$. The total-order restriction ($d=1$) changes both support and prior; its modal library adds 13 relations, attaining the enumerated minimum closure error $13/60$. With execution parameters jointly learned on a separate corpus, truth accounts for $99.46\%$ of retained libraries (Appendices~\ref{app:reference-validation}--\ref{app:full-recurrent}).
 
\paragraph{Predictive reuse and alternative fitting.}
Using five additional independently generated skill libraries, we evaluate transfer from the six $i\to j\to i$ training compositions against six distinct-skill $i\to j\to k$ compositions. Each dataset has
120 training traces and 60 tests per familiar/unseen category. All adjacent transitions are observed in training, but the distinct-skill triples in the unseen condition are not. Without training boundaries or labels, and with parameters frozen
at test time, RPOS attains unseen NLL $1.3685$, versus $1.4003$ for
SEQ-HSMM, and $1.5281$ for total-order RPOS. Oracle training paths give $1.3549$.
RPOS has lower unseen-composition NLL than every tested
non-oracle baseline on all five datasets (Appendix~\ref{app:frozen-transfer}).

A post-hoc differentiable relaxation retains exact path marginalization
under its relaxed model.  On the fixed-execution corpus, continuation recovers the generating library after strict projection in all four initializations. The soft model achieves mean NLL $1.4603$ (SD $0.0006$),
compared with $1.4591$ for the previously fitted MCMC
predictive mixture. Settings  and runtime comparisons with unmatched timing scopes appear in Appendix~\ref{app:differentiable-extension}.

 \subsection{Workflow Recovery and Compositional Generalization}
 \label{sec:taskbench-v3-main}

An independent simulator generates normal executions, benign repetitions, and dependency repairs for 48 TaskBench Multimedia workflows with 4--7 actions~\citep{shen2024taskbench}. Each workflow is fitted as one skill with known whole-trace boundaries,
using 6 or 24 training traces balanced across conditions; models receive action sequences but not the workflow graphs or simulator states. Training first-occurrence orders
cover both directions of every incomparable pair with 3,456 held-out traces.

 \paragraph{Recovery and recurrent prediction.}

RPOS recovers $47/48$ closures at $n=6$ and $48/48$ at $n=24$.
First-occurrence intersection recovers all 48 at both training-set sizes, as implied
by complete valid traces and the prescribed coverage. Intersection+RFS
uses this graph with the same recurrent scorer and training-only exact
integration over execution parameters; it tests the added value of
Bayesian structure inference, not the validity mechanism.
It predicts better at $n=6$; at $n=24$, all paired difference intervals
include zero. Both methods outperform the sequence baselines.
 Relative to the no-invalidation ablation (\(\kappa=0\)), RPOS improves repair prediction but worsens benign-repeat prediction (Table~\ref{tab:taskbench-v3-main}). Here \(\kappa=\sigma(\omega)\in(0,1)\) is the invalidation strength.
In TaskBench, \(\kappa\) is sampled over \(\{0.25,0.75,1\}\); the value
\(\kappa=1\) is treated as the full-invalidation limit \(\omega\to\infty\).
The \(\kappa=0\) ablation directly fixes the invalidation strength to
zero, rather than taking \(\omega\to-\infty\), removing downstream
invalidation and its associated backward-disruption cost, while allowing repeated
actions.

 \begin{table}[t]
\centering\small
\caption{\textbf{TaskBench with 24 training traces per workflow.}
Length-conditioned NLL/action, averaged over 48 workflows
($\downarrow$). \emph{Exact}: recovered closures.}
 \label{tab:taskbench-v3-main}
 \begin{tabular}{@{}lrrrr@{}}
 \toprule
 Model & Exact /48 & Normal & Benign repeat & Repair \\
 \midrule
RPOS & 48 & 0.6886 & 1.2856 & 1.2713 \\
RPOS, $\kappa=0$ & 48 & 0.7142 & 1.2386 & 1.3433 \\
Intersection+RFS & 48 & 0.6886 & 1.2855 & 1.2713 \\
Intersection+RFS, $\kappa=0$ & 48 & 0.7143 & 1.2386 & 1.3433 \\
CompILE-CPA+SM & -- & 0.9534 & 1.6010 & 1.4398 \\
SEQ-HSMM & -- & 0.9645 & 1.4094 & 1.3263 \\
 \bottomrule
 \end{tabular}
 \end{table}

\paragraph{Unseen ordering combinations.}
A separate repeat-free study on 30 workflows withholds one legal
combination of ordering choices for two incomparable action pairs,
while exposing both orientations of each pair during training.
At $n=24$, RPOS achieves unseen-combination NLL $0.6174$, versus
$0.6276$ for Intersection+RFS, $2.3133$ for total-order RPOS,
$1.3660$ for SEQ-HSMM, and $1.5143$ for CompILE-CPA+SM.
The paired  \textit{RPOS-minus-Intersection+RFS} difference is $-0.01022$
nats/action, despite identical extracted closures.
When distinguishing unseen valid sequences from controls that violate exactly one true precedence relation, RPOS and Intersection+RFS achieve AUROCs of $0.9950$ and $0.9949$, respectively.

Some held-out executions also contain previously unseen orientations
of unselected pairs. On the prespecified 22-workflow subset without
this additional local novelty, Intersection+RFS has lower NLL at
both budgets ($0.4520$ versus $0.4521$ at $n=24$), and the
intersection violation score achieves AUROC $1.000$.
The advantage over intersection is therefore setting-dependent
and concerns predictive distributions, not better point-graph
recovery or uniformly superior compositional generalization.
The no-invalidation ablation performs similarly on this repeat-free
task. Full results and diagnostics appear in
Appendix~\ref{app:taskbench-multijump-data}; bootstrap intervals
condition on the fixed data and fitted models.

 \subsection{Skill Discovery and Reuse in Retail Traces}
 \label{sec:retail}

The $\tau^3$-Retail corpus, derived from $\tau$-bench~\citep{yao2024taubench,barres2025tau2}, contains 436 modelling traces and 7,085 occurrences over 24 CPA labels: 372 traces from 93 training tasks and 64 from 16 internal-development tasks. Appendix~\ref{app:retail-evaluation} documents annotation provenance and a separate 20-trace final test. The evaluation focuses on prediction and structural analysis.

\begin{figure}[t]
\centering
\includegraphics[width=\linewidth]{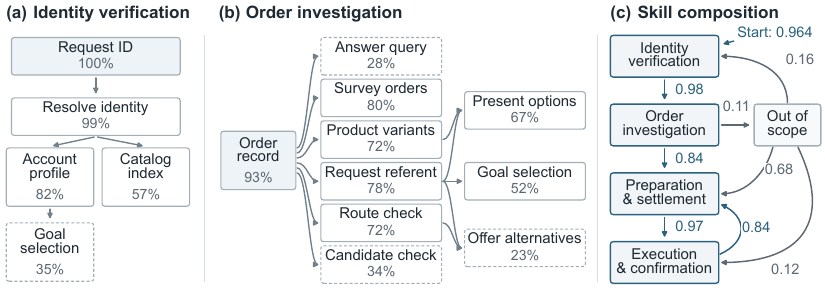}
\caption{\textbf{Retail skills and composition.}
Training-only s102 fit ($K=5$); selection and naming are post hoc.
(a,b) Node percentages show the fraction of each action’s occurrence responsibility assigned to the displayed skill ($\ge20\%$; dashed below $50\%$); Arrows are transitively reduced after thresholding within-run
relation frequencies at $0.70$.
(c) Mean transition probabilities $\ge0.10$.
Missing arrows imply neither independence nor zero transition probability.}
\label{fig:retail-library-composition}
\label{fig:retail-transitions}
\end{figure}

\paragraph{Learned skills and their composition.}
Figure~\ref{fig:retail-library-composition} shows two skills and transitions
among all five skills from a training-only fit (Full library: Figure~\ref{fig:retail-skills}). Within these
skills, identity resolution precedes account retrieval, while order
retrieval branches into query answering, variant retrieval, and other
information-gathering actions. CPA labels may appear in multiple skills:
"goal selection" appears in both displayed skills. Between-skill
transitions compose these local partial orders into a recurrent
procedure. Within-run mean transition probabilities are $0.98$ from
identity verification to investigation, $0.84$ from investigation to
preparation, and $0.97$ from preparation to execution. The reverse
transition from execution to preparation has probability $0.84$,
allowing recurrence across skill instances.  The run and skills were selected post hoc for illustration; skill names were assigned after fitting (Appendix~\ref{app:retail-k5-diagnostics}).

\paragraph{Comparison with sequence models.}
The illustrated RPOS fit uses all five skills, whereas
CompILE-CPA+SM assigns $95.8\%$ of occurrences to two codes.
The two most-used codes account for at least $92\%$ in 11 of
12 fits (Figure~\ref{fig:retail-composition}).
This describes code usage, not
semantic correctness.  With four 30,000-sweep runs per capacity, RPOS's mean development NLL falls from $1.821$ at $K=4$ to $1.737$ at $K=8$
(Table~\ref{tab:prediction}). It is lower than CompILE-CPA+SM at $K=4,8$ but slightly higher at $K=5,6$;

On the separate 20-trace final test, RPOS has NLL
$1.600$ and $1.590$ at $K=5,8$, versus $1.305$ for SEQ-HSMM and
$1.303$ for bigram. Thus, RPOS does not achieve the lowest sequence NLL on Retail. Unlike the sequence baselines, it explicitly represents within-skill
precedence constraints, which can inform dependency-aware scheduling.
Training budgets differ across methods; development results appear
in Appendix~\ref{app:retail-evaluation}.

\paragraph{Source training versus adaptation.}
A post-hoc follow-up uses the previously evaluated five tasks, with
one support trace and three queries each. \textsc{Shared} fixes the
source-trained library and adapts $(\pi,P)$; \textsc{Support-only} learns both the skill library and composition parameters from the same demonstration; \textsc{Frozen} leaves the source
model unchanged. Across all four $K=5$ source chains,
\textsc{Shared} achieves query NLL $1.7798$ after 20 updates,
versus $2.4001/2.2785$ for \textsc{Support-only} after 2,000 and 10,000 sweeps, respectively. However, \textsc{Frozen} achieves lower query NLL ($1.5920$): adaptation worsens
prediction on every task, and 200 updates do not change the ranking.
All three sequence baselines have lower adapted query NLL
 (Table~\ref{tab:retail-sealed-adaptation}).

Separately, strict projection without refitting worsens the differentiable
model's internal-development NLL in all 16 fits across $K=4,5,6,8$; at $K=5$, the mean rises from $1.8191$ to $2.2698$.
Two local relations recur in all fits. This result concerns projection without refitting and does not establish that strict partial-order models generally predict worse. (Appendix~\ref{app:retail-differentiable-projection}).

\subsection{Downstream Evaluation of the Execution System}
\label{sec:downstream-execution}

We compare a stepwise tool agent ($N$) with an executor ($G$)
on 120 paired synthetic Retail tasks, generated with new parameter
draws from 23 task families used during development. Both use
\texttt{qwen3.8-flash}, identical requests and tools, and separate
copies of the same initial environment. Expected outcomes are
available only to the evaluator. Whereas $N$ calls the model to
select each action from the interaction history, $G$ combines
model-extracted request fields with the five-skill library from
run s102, predefined CPA-to-API mappings, state updates, and
policy checks. The library and controller are fixed before
evaluation. Resource totals include all online model calls,
including those for request updates and fallback, and those made
during unsuccessful episodes.

Strict success requires correct task outcomes and final responses,
authentication, policy compliance, required supporting evidence,
receipt of required user events, and no execution failure.
$G$ achieves strict success on $120/120$ tasks, compared with
$103/120$ for $N$; business completion is $120/120$ and $119/120$,
respectively. $G$ reduces online token use by $86.97\%$ and model
requests by $83.77\%$ (Table~\ref{tab:downstream-execution}).
The paired, family-stratified $95\%$ bootstrap interval for the
token ratio $G/N$ is $[0.1111,0.1513]$.
No task succeeds under $N$ but fails under $G$. Assuming independent
task-parameter draws, the one-sided $95\%$ upper confidence bound
on the probability of $N$ succeeding and $G$ failing is $2.47\%$.
This is sufficient to meet the prespecified five-percentage-point
non-inferiority margin for strict success over the evaluated mix
of task families. The comparison evaluates the complete executor,
not the learned precedence relations in isolation
(Appendix~\ref{app:downstream-execution}).

\begin{table}[t]
  \centering
  \caption{\textbf{Online execution on 120 paired synthetic Retail tasks.}
  $N$: stepwise agent; $G$: executor.
  Token totals include calls for request updates and fallback,
  as well as calls from unsuccessful episodes.}
  \label{tab:downstream-execution}
  \begin{tabular}{lcc}
    \toprule
    \textbf{Metric} & \textbf{$N$: Stepwise} & \textbf{$G$: Executor} \\
    \midrule
    Strict success (\%) & 85.8 & 100.0 \\
    Model requests (per task) & 8.22 & 1.33 \\
    Token use (thousands per task) & 23.10 & 3.01 \\
    \bottomrule
  \end{tabular}
\end{table}

\paragraph{Illustrative parallel scheduling.}
A separate mock workload rather than live tool calls compares sequential and parallel scheduling
on the displayed investigation graph. With ten required one-second
jobs and sufficient concurrency, parallel scheduling reduces mean
completion time from $10.011\,\mathrm{s}$ to $3.004\,\mathrm{s}$
across three paired runs: approximately $70\%$ less time
($3.33\times$ speedup). Both schedules execute the same jobs and
respect all displayed dependencies (Appendix~\ref{app:retail-dag-latency}).

 \section{Conclusion and Limitations}
 \label{sec:conclusion}
 \label{sec:limitations}
 
RPOS learns inspectable, reusable skill libraries within a probabilistic framework that separates shared action-precedence structure from each skill instance’s evolving execution state. Path
marginalization supports joint inference of boundaries, assignments,
and reusable structures. Controlled experiments demonstrate improved recovery with path marginalization and prediction on unseen skill compositions. A differentiable relaxation provides an alternative optimization-based fitting method. On synthetic Retail tasks, our execution system reduces online model calls and token use while meeting the prespecified non-inferiority margin for strict task success. A separate mock workload illustrates the completion-time benefit of parallel scheduling.

\section*{Reproducibility Statement}
The appendices document the model specifications, derivations,
data-generation procedures, and experimental protocols.
An anonymized supplementary package provides the inference,
sampling, differentiable relaxation, and execution code.
As detailed in Appendix~\ref{app:downstream-execution}, we archive
all 1,341 N/G execution records, together with prompts and
environment snapshots. These materials support offline replay
and recomputation of the reported downstream metrics without
additional model calls.

\bibliographystyle{plainnat}
\bibliography{reference}
\appendix
============================================================================
% ============================================================================
\section{Model and Inference Details}
\label{app:model-inference}
\label{sec:notation}
% ============================================================================

This appendix specifies the model, recurrent block likelihood, and posterior
updates. We use $K$ for the number of reusable skill types, $d$ for the
product-order dimension, and $J_n$ for the number of canonical
procedural-action (CPA) occurrences in trace $n$. Block endpoints are
one-indexed and inclusive. The validity state is computed deterministically
from each block's action history; it is not an additional latent variable.

% ----------------------------------------------------------------------------
\subsection{Model specification}
\label{app:model-specification}
% ----------------------------------------------------------------------------

For trace $n$, the observed sequence is
\[
  \vect x^{(n)}=(x^{(n)}_1,\ldots,x^{(n)}_{J_n})\in\Aset^{J_n}.
\]
A segmentation is an ordered sequence of boundaries
\[
  S_n=(0=s_{n0}<s_{n1}<\cdots<s_{nL_n}=J_n),
\]
with widths $w_{n\ell}=s_{n\ell}-s_{n,\ell-1}$ satisfying
$1\leq D_{\min}\leq w_{n\ell}\leq D_{\max}$.
Segment $\ell$ is assigned a skill label $z_{n\ell}\in\{1,\ldots,K\}$.
We call $(S_n,z_n)$ a \emph{labelled path} and write $\mathcal S(J_n)$
for the set of legal segmentations. We condition on the observed trace
lengths and assume $\mathcal S(J_n)\neq\varnothing$ for every trace.

For $0<\delta_B<1$, the normalized segmentation prior is
\begin{equation}
  p(S_n\mid J_n,\delta_B)
  =\frac{\delta_B^{L_n-1}(1-\delta_B)^{J_n-L_n}}
         {C_{J_n}(\delta_B)}\,
    \ind[S_n\in\mathcal S(J_n)],
  \label{eq:notation-seg-prior}
\end{equation}
where
\[
  C_J(\delta_B)
  =\sum_{S\in\mathcal S(J)}
    \delta_B^{L(S)-1}(1-\delta_B)^{J-L(S)}
\]
and $L(S)$ is the number of segments in $S$. Skill labels follow
\[
  p(z_n\mid S_n,\pi,P)
  =\pi_{z_{n1}}\prod_{\ell=2}^{L_n}P_{z_{n,\ell-1},z_{n\ell}},
\]
where $\pi$ is a probability vector and $P$ is row-stochastic with
$P_{kk}=0$. This no-self-transition specification requires $K\geq2$.
Excluding adjacent instances of the same skill is a modelling restriction:
each instance resets its validity state, so two adjacent same-type instances
are not generally equivalent to a single longer instance.

\paragraph{Skill action supports and templates.}
Each skill $k$ has a fixed finite nonempty action support
$\Aset_k\subseteq\Aset$, with $m_k=|\Aset_k|$. We index template
nodes directly by their CPA labels, so no separate role set or
role-to-CPA map is needed. Repeated occurrences of a label execute the
same node within a skill, while the same label may index distinct nodes
in different skill templates.

The support $\Aset_k$ specifies which actions may occur in skill $k$,
not which actions must occur in every invocation. Restricted
skill-specific supports therefore supply prior knowledge about admissible
action membership. In the Retail experiments, every skill instead uses
the full 24-label vocabulary, $\Aset_k=\Aset$ for all $k$, so no
skill-specific action membership restrictions are supplied. The model
infers boundaries, assignments, precedence relations, and segment-level
dynamics; it does not learn hard action-support subsets.

A utility matrix $U_k\in\mathbb R^{m_k\times d}$, with rows indexed
by $c\in\Aset_k$, induces the strict partial order $H_k=h(U_k)$:
\begin{equation}
  c\succ_{H_k}c'
  \quad\Longleftrightarrow\quad
  U_{k,c,j}>U_{k,c',j}\quad\text{for all }j=1,\ldots,d.
  \label{eq:notation-product-order}
\end{equation}
The relation $c\succ_{H_k}c'$ denotes template precedence, not a
requirement that every occurrence of $c$ precede every occurrence of $c'$.
Distinct labels are incomparable when neither utility row strictly
dominates the other. At fixed remaining parameters, the likelihood depends
on $U_k$ only through $H_k$.

Define the compatibility indicator
\begin{equation}
  \chi_{n,k}(a,b)
  =\ind\!\left[x^{(n)}_t\in\Aset_k
       \text{ for all }t=a,\ldots,b\right].
  \label{eq:notation-compatibility}
\end{equation}
A block is compatible with skill $k$ if and only if $\chi_{n,k}(a,b)=1$;
otherwise its likelihood under that skill is zero. When
$\Aset_k=\Aset$ for every skill, compatibility imposes no
skill-specific exclusion on blocks over the observed vocabulary.

Write $\mathcal X=\{\vect x^{(n)}\}_{n=1}^N$,
$\vect J=(J_1,\ldots,J_N)$, $S=(S_1,\ldots,S_N)$, and
$z=(z_1,\ldots,z_N)$. We specify the model with $\delta_B$ and
$\epsilon$ fixed. The correlation $\rho$ is inferred and included in
$\Theta$. Let
\[
  \Theta=(U,\vartheta,\pi,P,\rho),\qquad
  \vartheta=(\beta,\omega,\lambda_{\mathrm{rep}},\lambda_{\mathrm{back}}),
\]
and
\[
  \phi=(\delta_B,\epsilon,K,d,
        \{\Aset_k\}_{k=1}^K,D_{\min},D_{\max}).
\]
The joint density is
\begin{equation}
\begin{aligned}
  p(\mathcal X,S,z,\Theta\mid\vect J,\phi)
  ={}&p(U\mid\rho)p(\vartheta)p(\pi)p(P)p(\rho)\\
  &\times\prod_{n=1}^N\Biggl[
    p(S_n\mid J_n,\delta_B)\,
    p(z_n\mid S_n,\pi,P)\\
  &\hspace{35mm}\times\prod_{\ell=1}^{L_n}
    e_{n,z_{n\ell}}(s_{n,\ell-1}+1,s_{n\ell})\Biggr],
\end{aligned}
\label{eq:joint-model-app}
\end{equation}
where $e_{n,k}$ is defined below. Fixed coordinates of $\vartheta$ are
conditioned on, with their prior factors omitted. If an experiment fixes
$\rho$ rather than inferring it, then $\rho$ is moved from $\Theta$ to
$\phi$ and the factor $p(\rho)$ is omitted; we state this exception where
it applies.
% ----------------------------------------------------------------------------
\subsection{Recurrent execution within a skill instance}
\label{app:recurrent-example}
% ----------------------------------------------------------------------------

For a compatible block $x^{(n)}_{a:b}$ assigned to skill $k$, write
its observed action sequence as
\[
  y_u=x^{(n)}_{a+u-1}\in\Aset_k,\qquad
  u=1,\ldots,T,\qquad T=b-a+1.
\]
Here, $y_u$ is the observed CPA label itself, not an additional latent
variable. Each candidate block starts from $\vect q_0=\vect0$,
with one state coordinate per $c\in\Aset_k$ and no carry-over
from earlier blocks. For $\omega\in\mathbb R$, let
$\sigmoid(\omega)=(1+e^{-\omega})^{-1}$. After action $y_u$ executes,
\begin{equation}
  q_u(c)=
  \begin{cases}
    1, & c=y_u,\\[2pt]
    q_{u-1}(c)\bigl[1-\ind[y_u\succ_{H_k}c]\sigmoid(\omega)\bigr],
      & c\neq y_u.
  \end{cases}
  \label{eq:notation-q-update}
\end{equation}
Executing an action sets its own validity to one and attenuates the validity
of all its strict successors, including indirect successors. Thus
$\vect q_u\in[0,1]^{m_k}$. This is a model-defined state, not an observed
measure of environment validity.

Let $\Pred_{H_k}(c)=\{v\in\Aset_k:v\succ_{H_k}c\}$ include all strict
predecessors. Before step $u$, frontier compatibility is
\begin{equation}
  F_u(c)=\prod_{v\in\Pred_{H_k}(c)}q_{u-1}(v),
  \label{eq:frontier-full}
\end{equation}
with an empty product equal to one. Progress and backward disruption are
\begin{align}
  Q_u(c)
  &=\log\!\left[1+\sum_{v\in\Aset_k\setminus\{c\}}
     \ind[c\succ_{H_k}v]\bigl(1-q_{u-1}(v)\bigr)\right],
  \label{eq:progress-utility}\\
  C_u^{\mathrm{back}}(c)
  &=\sigmoid(\omega)\sum_{v\in\Aset_k\setminus\{c\}}
     \ind[c\succ_{H_k}v]q_{u-1}(v).
  \label{eq:backward-cost}
\end{align}
For finite nonnegative $\beta$, $\lambda_{\mathrm{rep}}$, and
$\lambda_{\mathrm{back}}$, the unnormalized choice weight is
\begin{equation}
  W_u(c)=F_u(c)\exp\!\left\{
    \beta Q_u(c)-\lambda_{\mathrm{rep}}q_{u-1}(c)
    -\lambda_{\mathrm{back}}C_u^{\mathrm{back}}(c)\right\}.
  \label{eq:notation-weight}
\end{equation}
For $\epsilon\in[0,1]$, the next-action distribution is
\begin{equation}
  p_{\RFS}(y_u=c\mid y_{<u},H_k,\vartheta,\epsilon)
  =(1-\epsilon)\frac{W_u(c)}{\sum_{v\in\Aset_k}W_u(v)}
    +\frac{\epsilon}{m_k}.
  \label{eq:notation-rfs}
\end{equation}
The block likelihood is defined piecewise:
\begin{equation}
  e_{n,k}(a,b)=
  \begin{cases}
    \displaystyle\prod_{u=1}^T
      p_{\RFS}(y_u\mid y_{<u},H_k,\vartheta,\epsilon),
      & \chi_{n,k}(a,b)=1,\\[4pt]
    0, & \chi_{n,k}(a,b)=0.
  \end{cases}
  \label{eq:block-likelihood-full}
\end{equation}
For a compatible block, every state update and sum is indexed by
labels in $\Aset_k$.

Every finite nonempty partial order has a node with no predecessors.
Such a node has $F_u(c)=1$ and a strictly positive exponential factor,
so $\sum_{c\in\Aset_k} W_u(c)>0$. The structured component of
Equation~\eqref{eq:notation-rfs} is therefore well defined.
When $\epsilon>0$, each action in $\Aset_k$ has probability at least $\epsilon/m_k$;
every compatible block consequently has positive likelihood, including
blocks with repeated labels and blocks longer than $m_k$ when permitted by the
duration support. For any fixed block length, these likelihoods sum to one
over all CPA strings, assigning zero probability outside $\Aset_k$.

\paragraph{Connection to repeat-free execution.}
Along a prefix that respects the partial order and contains no repeated
actions, validity is binary. For an unexecuted action, $F_u$ is its
predecessor-eligibility indicator and $C_u^{\mathrm{back}}=0$.
Holding the other parameters fixed, taking
$\lambda_{\mathrm{rep}}\rightarrow\infty$ suppresses previously executed
actions in the structured component while an unexecuted frontier action remains.
A repeat-free limit for the full mixture additionally requires
$\epsilon=0$ or a separately defined noise component that excludes
executed actions. With the stated uniform noise and fixed $\epsilon>0$,
every executed action still has probability at least $\epsilon/m_k$.
This repeat-free interpretation applies only up to $m_k$ executions;
the length-conditioned model does not impose termination when all actions
have executed.

\paragraph{Worked example.}
\begin{figure}[t]
  \centering
  % Recurrent execution: editable TikZ, scoped to the current figure.
% Preamble: \usepackage{tikz,amsmath,amssymb}
%           \usetikzlibrary{arrows.meta}
% Uses the available \linewidth without changing manuscript fonts or margins.
% The displayed binary states are the sigmoid(omega) -> 1 limit.
% All state and score values retain the supplied B,C,B,C,E example.
\begingroup
\definecolor{rpxSkill}{HTML}{2E8B6B}
\definecolor{rpxAlert}{HTML}{B0413A}
\definecolor{rpxInk}{HTML}{262626}
\definecolor{rpxSoft}{HTML}{626970}
\definecolor{rpxRule}{HTML}{D9DEE1}
\begin{tikzpicture}[x=\dimexpr\linewidth/14\relax,y=1cm,
  rpxTitle/.style={anchor=west,font=\small\bfseries,text=rpxInk,inner sep=0pt},
  rpxText/.style={font=\footnotesize,text=rpxInk,inner sep=1pt},
  rpxNote/.style={font=\footnotesize,text=rpxSoft,inner sep=0pt},
  rpxLeft/.style={rpxNote,anchor=west},
  rpxLabel/.style={rpxText,anchor=east},
  rpxRole/.style={circle,draw=rpxSkill,line width=0.7pt,
    fill=rpxSkill!5,minimum size=6mm,inner sep=0pt,
    font=\small,text=rpxInk},
  rpxEdge/.style={draw=rpxSkill,line width=0.7pt,
    -{Stealth[length=1.7mm,width=1.15mm]},shorten <=1.2pt,shorten >=1.2pt},
  rpxRule/.style={draw=rpxRule,line width=0.4pt}]
\path[use as bounding box] (0,0.24) rectangle (14,-8.53);
\def\rpxStateX#1{5.90+1.46*#1}
\def\rpxScoreX#1{5.70+1.85*(#1-1)}

% (a) Shared template and the corresponding predecessor products.
\node[rpxTitle] at (0.04,0) {(a) Shared template};
\node[rpxNote] at (1.72,-0.43) {$H_2:\ B\succ C\succ E$};
\node[rpxRole] (rpxB) at (0.52,-1.04) {$B$};
\node[rpxRole] (rpxC) at (1.72,-1.04) {$C$};
\node[rpxRole] (rpxE) at (2.92,-1.04) {$E$};
\draw[rpxEdge] (rpxB)--(rpxC);
\draw[rpxEdge] (rpxC)--(rpxE);
\node[rpxText,anchor=west] at (0.10,-1.67) {$F_u(B)=1$};
\node[rpxText,anchor=west] at (0.10,-2.13) {$F_u(C)=q_{u-1}(B)$};
\node[rpxText,anchor=west] at (0.10,-2.59)
  {$F_u(E)=q_{u-1}(B)\,q_{u-1}(C)$};
\node[rpxNote,align=center] at (1.72,-3.17)
  {Full-invalidation limit\\[2pt]$\operatorname{sigmoid}(\omega)\to1$};
\draw[rpxRule] (3.94,0.12)--(3.94,-3.43);

% (b) q_u is the state AFTER occurrence u; column 0 is initialization.
\node[rpxTitle] at (4.17,0) {(b) Validity after execution};
\node[rpxNote,anchor=east] at (13.90,0) {$x^{(n)}_{a:b},\ b=a+4$};
\fill[rpxAlert!4,rounded corners=2pt]
  ({\rpxStateX{3}-0.49},-0.27) rectangle ({\rpxStateX{3}+0.49},-2.82);
\node[rpxLabel] at (5.05,-0.52) {Step $u$};
\node[rpxLabel] at (5.05,-0.97) {Role $y_u$};
\foreach \u in {0,...,5}
  \node[rpxNote] at ({\rpxStateX{\u}},-0.52) {$\u$};
\node[rpxNote] at ({\rpxStateX{0}},-0.97) {--};
\foreach \u/\role in {1/B,2/C,3/B,4/C,5/E}{
  \draw[draw=rpxSkill!45,fill=rpxSkill!5,rounded corners=1.4pt,line width=0.5pt]
    ({\rpxStateX{\u}-0.35},-1.15) rectangle ({\rpxStateX{\u}+0.35},-0.79);
  \node[rpxText] at ({\rpxStateX{\u}},-0.97) {$\role$};
}
\draw[draw=rpxAlert,line width=0.9pt,rounded corners=1.4pt]
  ({\rpxStateX{3}-0.35},-1.15) rectangle ({\rpxStateX{3}+0.35},-0.79);
\draw[draw=rpxSkill,line width=0.9pt,rounded corners=1.4pt]
  ({\rpxStateX{4}-0.35},-1.15) rectangle ({\rpxStateX{4}+0.35},-0.79);
\draw[rpxRule] (4.17,-1.29)--(13.90,-1.29);
\foreach \role/\yy in {B/-1.64,C/-2.11,E/-2.58}
  \node[rpxLabel] at (5.05,\yy) {$q_u(\role)$};
\foreach \yy/\u/\value in {
  -1.64/0/0,-1.64/1/1,-1.64/2/1,-1.64/3/1,-1.64/4/1,-1.64/5/1,
  -2.11/0/0,-2.11/1/0,-2.11/2/1,-2.11/3/0,-2.11/4/1,-2.11/5/1,
  -2.58/0/0,-2.58/1/0,-2.58/2/0,-2.58/3/0,-2.58/4/0,-2.58/5/1}{
  \ifnum\value=1
    \fill[rpxSkill!9,rounded corners=1.3pt]
      ({\rpxStateX{\u}-0.35},{\yy-0.17}) rectangle ({\rpxStateX{\u}+0.35},{\yy+0.17});
    \node[rpxText,text=rpxSkill!85!black] at ({\rpxStateX{\u}},\yy) {$1$};
  \else
    \node[rpxNote] at ({\rpxStateX{\u}},\yy) {$0$};
  \fi
}
\draw[draw=rpxAlert,fill=rpxAlert!8,rounded corners=1.3pt,line width=0.7pt]
  ({\rpxStateX{3}-0.35},-2.28) rectangle ({\rpxStateX{3}+0.35},-1.94);
\node[rpxText,text=rpxAlert] at ({\rpxStateX{3}},-2.11) {$0$};
\draw[draw=rpxSkill,rounded corners=1.3pt,line width=0.7pt]
  ({\rpxStateX{4}-0.35},-2.28) rectangle ({\rpxStateX{4}+0.35},-1.94);
\node[rpxText,anchor=west] at (4.17,-3.19)
  {Repeat $B$: $q_3(C)=0$.\qquad Re-execute $C$: $q_4(C)=1$.};

% (c) F_u and all other scores use q_{u-1}, BEFORE occurrence u.
\draw[rpxRule] (0.04,-3.64)--(13.90,-3.64);
\node[rpxTitle] at (0.04,-3.97) {(c) Choice scores before execution};
\node[rpxLabel] at (4.82,-4.40) {Step $u$};
\foreach \u in {1,...,5}
  \node[rpxText] at ({\rpxScoreX{\u}},-4.40) {$\u$};
\draw[rpxRule] (0.04,-4.64)--(13.90,-4.64);
\node[rpxLeft,align=left] at (0.10,-5.30)
  {Frontier compatibility\\[2pt](before step $u$)};
\foreach \role/\yy in {B/-4.96,C/-5.37,E/-5.78}
  \node[rpxLabel] at (4.82,\yy) {$F_u(\role)$};
\foreach \yy/\u/\value in {
  -4.96/1/1,-4.96/2/1,-4.96/3/1,-4.96/4/1,-4.96/5/1,
  -5.37/1/0,-5.37/2/1,-5.37/3/1,-5.37/4/1,-5.37/5/1,
  -5.78/1/0,-5.78/2/0,-5.78/3/1,-5.78/4/0,-5.78/5/1}
  \node[rpxText] at ({\rpxScoreX{\u}},\yy) {$\value$};
\draw[draw=rpxAlert,fill=rpxAlert!8,rounded corners=1.3pt,line width=0.7pt]
  ({\rpxScoreX{4}-0.35},-5.95) rectangle ({\rpxScoreX{4}+0.35},-5.61);
\node[rpxText,text=rpxAlert] at ({\rpxScoreX{4}},-5.78) {$0$};
\draw[rpxRule] (0.04,-6.04)--(13.90,-6.04);
\fill[rpxAlert!4,rounded corners=2pt]
  ({\rpxScoreX{3}-0.54},-6.15) rectangle ({\rpxScoreX{3}+0.54},-7.38);
\node[rpxLeft] at (0.10,-6.36) {Progress};
\node[rpxLeft] at (0.10,-6.79) {Repeat term};
\node[rpxLeft] at (0.10,-7.22) {Downstream disruption};
\node[rpxLabel] at (4.82,-6.36) {$Q_u(y_u)$};
\node[rpxLabel] at (4.82,-6.79) {$q_{u-1}(y_u)$};
\node[rpxLabel] at (4.82,-7.22) {$C_u^{\mathrm{back}}(y_u)$};
\foreach \u/\value in {1/{\log 3},2/{\log 2},3/{\log 2},4/{\log 2},5/0}
  \node[rpxText] at ({\rpxScoreX{\u}},-6.36) {$\value$};
\foreach \yy in {-6.79,-7.22}{
  \foreach \u in {1,2,4,5}
    \node[rpxText] at ({\rpxScoreX{\u}},\yy) {$0$};
  \node[rpxText,text=rpxAlert] at ({\rpxScoreX{3}},\yy) {$1$};
}
\draw[rpxRule] (0.04,-7.49)--(13.90,-7.49);
\node[rpxLeft] at (0.10,-7.85) {Unnormalized weight};
\node[rpxLabel] at (4.82,-7.85) {$W_u(y_u)$};
\foreach \u/\value in {1/{3^{\beta}},2/{2^{\beta}},4/{2^{\beta}},5/1}
  \node[rpxText] at ({\rpxScoreX{\u}},-7.85) {$\value$};
% Split the long product over two lines, rather than shrinking the whole figure.
\node[rpxText,align=center,text=rpxAlert] at ({\rpxScoreX{3}},-7.85)
  {$2^{\beta}$\\[-1pt]$\times e^{-\lambda_{\mathrm{rep}}-\lambda_{\mathrm{back}}}$};
\draw[rpxRule] (0.04,-8.23)--(13.90,-8.23);
\node[rpxLeft] at (0.10,-8.48)
  {State values and unnormalized scores are not next-role probabilities.};
\end{tikzpicture}
\endgroup
  \caption{\textbf{Revisitation and repair within one skill instance.}
  The template is $B\succ_{H_2}C\succ_{H_2}E$, and the block is
  $(B,C,B,C,E)$. The figure uses the full-invalidation limit
  $\sigmoid(\omega)\rightarrow1$. Re-executing $B$ at step~3 sets
  $q_3(C)=0$, reducing $E$'s frontier compatibility to zero until $C$
  executes again. Step~3 is the only step with both a nonzero repeat term
  and a nonzero backward-disruption term. Uniform noise, when present,
  can still assign positive probability to an action with zero frontier
  compatibility.}
  \label{fig:recurrent}
\end{figure}

For the block $(B,C,B,C,E)$ under
$B\succ_{H_2}C\succ_{H_2}E$, the state before step~3 is
\[
  \bigl(q_2(B),q_2(C),q_2(E)\bigr)=(1,1,0),
\]
so $F_3(E)=1$. Revisiting $B$ gives
\[
  Q_3(B)=\log2,\qquad
  C_3^{\mathrm{back}}(B)=\sigmoid(\omega),
\]
and
\[
  W_3(B)=2^\beta\exp\!\left\{
    -\lambda_{\mathrm{rep}}
    -\lambda_{\mathrm{back}}\sigmoid(\omega)\right\}.
\]
The resulting state is
\[
  \bigl(q_3(B),q_3(C),q_3(E)\bigr)
  =\bigl(1,1-\sigmoid(\omega),0\bigr),
\]
so $F_4(E)=1-\sigmoid(\omega)$. This compatibility vanishes only in
the full-invalidation limit shown in Figure~\ref{fig:recurrent}.
Re-executing $C$ restores $q_4(C)=1$ and hence $F_5(E)=1$.
The model thus assigns probabilities to revisitation and repair without
introducing cycles into the shared template.

% ----------------------------------------------------------------------------
\subsection{Exact path inference and path-marginal structure updates}
\label{app:path-marginal}
% ----------------------------------------------------------------------------

Throughout this subsection, let
\[
  \xi=(\rho,\vartheta,\pi,P,\delta_B,\epsilon)
\]
collect the quantities held fixed during a structural update. The fixed
action supports, duration bounds, and observed trace lengths are understood.
For a legal block $[a,b]$, define
\begin{align}
  \kappa_{\delta_B}(a,b;J_n)
    &=(1-\delta_B)^{b-a}\delta_B^{\ind[b<J_n]},
    \label{eq:boundary-factor-app}\\
  \psi_{n,k}(a,b)
    &=\kappa_{\delta_B}(a,b;J_n)e_{n,k}(a,b).
    \label{eq:block-factor-app}
\end{align}
Their duration factors satisfy
\[
  \prod_{\ell=1}^{L_n}
  \kappa_{\delta_B}(s_{n,\ell-1}+1,s_{n\ell};J_n)
  =\delta_B^{L_n-1}(1-\delta_B)^{J_n-L_n}.
\]
For $j=1,\ldots,J_n$, let
\[
  \mathcal I_j
    =\{a\in\{1,\ldots,j\}:D_{\min}\leq j-a+1\leq D_{\max}\}.
\]
The forward recursion is
\begin{equation}
  \alpha_n(j,k)=\sum_{a\in\mathcal I_j}\psi_{n,k}(a,j)
  \begin{cases}
    \pi_k, & a=1,\\[3pt]
    \displaystyle\sum_{h=1}^K\alpha_n(a-1,h)P_{hk}, & a>1.
  \end{cases}
  \label{eq:notation-forward}
\end{equation}
An empty sum is zero. The terminal sum is
\begin{equation}
  Z_n(U)=\sum_{k=1}^K\alpha_n(J_n,k),
  \label{eq:notation-Z}
\end{equation}
with dependence on $\xi$ suppressed. Since the block factors omit only
the segmentation normalizer, the normalized trace likelihood is
\begin{equation}
  p(\vect x^{(n)}\mid J_n,U,\xi)
    =\frac{Z_n(U)}{C_{J_n}(\delta_B)}.
  \label{eq:marginal-trace-likelihood-app}
\end{equation}

\paragraph{Exact backward sampling.}
For a trace with $Z_n(U)>0$, sample the final skill from
\begin{equation}
  \Pr(z_{n,L_n}=k\mid\vect x^{(n)},U,\xi)
    =\frac{\alpha_n(J_n,k)}{Z_n(U)}.
  \label{eq:ffbs-final-skill-app}
\end{equation}
If the current backward state ends at $j$ with skill $k$, sample its
block start $a\in\mathcal I_j$ and, when $a>1$, its preceding skill $h$:
\begin{equation}
\begin{aligned}
  &\Pr(a,h\mid j,k,\vect x^{(n)},U,\xi)\\
  &\quad=\frac{\psi_{n,k}(a,j)}{\alpha_n(j,k)}
    \begin{cases}
      \pi_k, & a=1,\ h=\varnothing,\\[2pt]
      \alpha_n(a-1,h)P_{hk}, & a>1,\ h\in\{1,\ldots,K\}.
    \end{cases}
\end{aligned}
\label{eq:ffbs-backward-app}
\end{equation}
All other choices have probability zero. Backward sampling visits only
states with positive forward weight. If $a>1$, continue with
$j\leftarrow a-1$ and $k\leftarrow h$; otherwise stop.
This forward-filtering backward-sampling (FFBS) procedure gives an exact
draw from
\[
  p(S_n,z_n\mid\vect x^{(n)},U,\xi).
\]
Exactness concerns this conditional path distribution, not finite-run
exploration of the global parameters.

\paragraph{Path-marginal structural target.}
Define
\[
  \Pi_\xi(U,S,z)=p(U,S,z\mid\mathcal X,\xi).
\]
Its utility marginal is
\[
  \overline\Pi_\xi(U)
    =\sum_{S,z}\Pi_\xi(U,S,z)
    \propto p(U\mid\rho)\prod_{n=1}^N Z_n(U),
\]
because $\prod_n C_{J_n}(\delta_B)$ is constant when only $U$ changes.
The path-marginal score is therefore
\begin{equation}
  \ell_{\mathrm{marg}}(U)=\sum_{n=1}^N\log Z_n(U).
  \label{eq:marginal-score-app}
\end{equation}
For $U'\sim q_U(\cdot\mid U,\rho)$, the log Metropolis--Hastings ratio is
\begin{align}
  \log R_U^{\mathrm{marg}}
  ={}&\ell_{\mathrm{marg}}(U')-\ell_{\mathrm{marg}}(U)
      +\log p(U'\mid\rho)-\log p(U\mid\rho)\nonumber\\
   &+\log q_U(U\mid U',\rho)-\log q_U(U'\mid U,\rho).
  \label{eq:marginal-mh-app}
\end{align}
The acceptance probability is $\min\{1,R_U^{\mathrm{marg}}\}$.
For a symmetric Gaussian row proposal with a state-independent row-selection
rule, the proposal terms cancel. Unlike a path-conditional update, this
ratio evaluates the proposed structure after summing over all admissible
labelled paths. The segmentation normalizer remains necessary for normalized
prediction and for updates that change $\delta_B$.

\paragraph{Partially collapsed ordering.}
Let $K_{\mathrm{marg},\xi}$ preserve $\overline\Pi_\xi$. Define
\begin{equation}
\begin{aligned}
  &K_{\mathrm{pc},\xi}\bigl((U,S,z),dU'\,dS'\,dz'\bigr)\\
  &\qquad=K_{\mathrm{marg},\xi}(U,dU')\,
          \Pi_\xi(dS'\,dz'\mid U').
\end{aligned}
\label{eq:pc-kernel-app}
\end{equation}

\begin{proposition}
\label{prop:path-marginal-invariance}
For fixed $\xi$, the composed kernel $K_{\mathrm{pc},\xi}$ preserves
the joint posterior $\Pi_\xi$.
\end{proposition}

\begin{proof}
Using invariance of $K_{\mathrm{marg},\xi}$ for the utility marginal,
\begin{align*}
  &\int\Pi_\xi(dU,dS,dz)\,
    K_{\mathrm{pc},\xi}\bigl((U,S,z),dU'\,dS'\,dz'\bigr)\\
  &\quad=\left[\int\overline\Pi_\xi(dU)\,
                      K_{\mathrm{marg},\xi}(U,dU')\right]
                \Pi_\xi(dS'\,dz'\mid U')\\
  &\quad=\overline\Pi_\xi(dU')\Pi_\xi(dS'\,dz'\mid U')\\
  &\quad=\Pi_\xi(dU',dS',dz').
\end{align*}
\end{proof}

We implement Equation~\eqref{eq:pc-kernel-app} by refreshing the paths
immediately after every marginal MH attempt, including rejection:
\[
  U\xrightarrow{\text{path-marginal MH}}U_{\mathrm{new}}
   \xrightarrow{\text{FFBS}}(S_{\mathrm{new}},z_{\mathrm{new}})
   \xrightarrow{\text{path-conditioned updates}}\cdots.
\]
On rejection, $U_{\mathrm{new}}=U$, but a fresh path is still drawn.
In this implementation, no path-conditioned update intervenes between
the marginal attempt and the refresh. This is the ordering covered by
Proposition~\ref{prop:path-marginal-invariance}.

Appendix~\ref{app:reference-validation} reports finite-state checks of
the forward recursion, FFBS sampler, recurrent scorer, and composed
transition, together with a stale-path negative control. These checks concern
the tested implementations and do not establish global posterior convergence.

% ----------------------------------------------------------------------------
\subsection{Priors and posterior updates}
\label{app:kernels}
\label{app:priors}
% ----------------------------------------------------------------------------

For the continuous recurrent-parameter specification, the priors are
\begin{align}
  \vect U_{k,c}\mid\rho
    &\sim\mathcal N(\vect0,\Sigma_\rho),
    &\Sigma_\rho&=(1-\rho)I_d+\rho\vect1_d\vect1_d^\top,\nonumber\\
  \beta,\lambda_{\mathrm{rep}},\lambda_{\mathrm{back}}
    &\stackrel{\mathrm{ind}}{\sim}\operatorname{Gamma}(2,2),\nonumber\\
  \omega&\sim\mathcal N(0,2^2),\nonumber\\
  \pi&\sim\operatorname{Dir}(\eta_\pi\vect1_K),\nonumber\\
  P_{h,-h}&\sim\operatorname{Dir}(\eta_P\vect1_{K-1}),
    &P_{hh}&=0.
  \label{eq:priors-app}
\end{align}
% AUTHOR CHECK: The supplied excerpt does not identify the Gamma convention.
% Verify whether Gamma(2,2) means shape--rate or shape--scale, and state the
% convention here. Do not infer it from the pair of numbers alone.
Utility rows, indexed by $c\in\Aset_k$, are independent conditional
on $\rho$, and the remaining prior
factors are independent. We use $\eta_\pi=\eta_P=1$ unless an experiment
specifies otherwise. Positive definiteness requires
$-1/(d-1)<\rho<1$ for $d>1$; when $d=1$, $\Sigma_\rho=[1]$ and this
utility prior does not depend on $\rho$.

The continuous-$\rho$ specification uses
\[
  p_{\mathrm c}(\rho)\propto
    f_{\operatorname{Beta}(1,1/6)}(\rho)\,
    \ind[0<\rho<1-5\times10^{-3}].
\]
A grid-based specification instead defines a discrete prior. For its
stated grid $\{\rho_i\}_{i=1}^{G}$, density-proportional prior masses are
\[
  p_{\mathrm g}(\rho_i)
  =\frac{f_{\operatorname{Beta}(1,1/6)}(\rho_i)}
         {\sum_{j=1}^{G}f_{\operatorname{Beta}(1,1/6)}(\rho_j)}.
\]
Its conditional update draws from masses proportional to
$p(U\mid\rho_i)p_{\mathrm g}(\rho_i)$. Such a draw is exact for the
discrete target, not for the continuous truncated prior. The applicable
prior, support or grid, and fixed-versus-inferred status are specified
with each experiment.

We use the shape--rate convention for $\operatorname{Gamma}(2,2)$,
with density $p(x)=4x\exp(-2x)$ for $x>0$.

In the headline controlled experiments, $\rho$, $\delta_B$, and $\epsilon$
are fixed unless stated otherwise. Fixed execution parameters are
conditioned on, and experiments using discrete execution-parameter priors
use their separately stated specifications rather than the continuous
priors above.

A path-conditional sweep applies
\begin{equation}
  \operatorname{FFBS}(S,z)
  \longrightarrow(\pi,P)
  \longrightarrow U_{\mathrm{cond}}
  \longrightarrow(\rho,\vartheta),
  \label{eq:sweep-order}
\end{equation}
with inactive coordinates omitted. At the stated cadence, the
path-marginal transition and its immediate conditional refresh are inserted
as one block:
\[
  U_{\mathrm{marg}}\longrightarrow\operatorname{FFBS}(S,z).
\]
Proposal scales, update cadences, run lengths, and active coordinates are
reported with the corresponding experiments. The auxiliary local
relabel/split/merge/shift path kernel is not used in the reported fully
latent runs; its implementation and tests are retained in the accompanying
artifact.

Skill-label exchangeability holds only for permutations that preserve the
fixed action supports and slot-specific priors. Under these symmetries,
permutation-invariant summaries such as co-clustering, sorted skill usage,
transition spectra, and relation counts avoid artificial disagreement due
to relabelling. When action supports distinguish slots, their identities must
also be respected in the diagnostics. Alignment to synthetic truth is used
only for recovery evaluation, not to establish convergence.

% Requires: amsmath, amssymb, booktabs, tabularx, array, natbib.
% Uses the existing manuscript macros: \Aset, \vect, and \RFS.
\begin{table*}[tp]
\centering
\footnotesize
\setlength{\tabcolsep}{3.2pt}
\renewcommand{\arraystretch}{1.15}

\caption{\textbf{Components, literature connections, and scope.}
CPA sequences, the skill count \(K\), and skill-role interfaces are fixed
inputs; boundaries, assignments, partial-order templates, and segment-level
dynamics are inferred. The relation \(r\succ_{H_k}s\) denotes template
precedence, not a hard ordering constraint on every observed occurrence.
No phase-guided seed segmentation, global instance-level partial order,
or poset-substitution hierarchy is used.}
\label{tab:model-components}

\begin{tabularx}{\textwidth}{@{}
>{\raggedright\arraybackslash}p{0.12\textwidth}
>{\raggedright\arraybackslash}p{0.24\textwidth}
>{\raggedright\arraybackslash}p{0.19\textwidth}
>{\raggedright\arraybackslash}X@{}}
\toprule
\textbf{Component} & \textbf{Mathematical object}
& \textbf{Literature connection} & \textbf{Role and scope} \\
\midrule

Actions allowed in each skill
  & $\Aset_k\subseteq\Aset$, $m_k=|\Aset_k|$
  & Every skill has one graph node for each CPA label in the shared vocabulary.
  & Action supports and $K$ are fixed before fitting. Each supported
CPA label indexes one node in the skill template, reused by all
occurrences of that label. In Retail, $\Aset_k=\Aset$ for every
skill. An instance need not contain every supported action.
  \\
\addlinespace[3pt]

Reusable partial-order skill types
& \(U_k\in\mathbb R^{m_k\times d}\)\newline
  \(H_k=h(U_k)\)\newline
  \(r\succ_{H_k}s\) iff\newline
  \(U_{k,rj}>U_{k,sj}\) for all \(j\)\newline
  \(\mathcal H=(H_1,\ldots,H_K)\)
& Latent product-order representations for Bayesian precedence
  inference~\citep{li2026bpop}.
& The shared order \(H_k\) is inferred through \(U_k\), with \(d\)
  fixed and \(\rho\) fixed or inferred as specified. Roles are
  incomparable when neither utility row strictly dominates the other.
  Matrices inducing the same \(H_k\) have the same likelihood at fixed
  remaining parameters, but need not have equal prior density.
\\
\addlinespace[3pt]

Recurrent execution within an instance
& \(\vect q_0=\vect0\), \(\vect q_u\in[0,1]^{m_k}\)\newline
  \(F_u(r)\), \(Q_u(r)\), \(C_u^{\mathrm{back}}(r)\)\newline
  \(p_{\RFS}(y_u\mid y_{<u},H_k,\vartheta,\epsilon)\)
& Change propagation and build systems motivate tracking which outputs
  require updating after earlier inputs change
  \citep{acar2013consistent,mokhov2020build}.
& The state is replayed deterministically from each candidate block's
  role history, not observed from the environment or sampled separately.
  Executing a role restores its own validity and attenuates downstream
  validity. This permits repetition and repair-like behaviour without
  adding nodes or cycles; the state is not a causal environment model.
\\
\addlinespace[3pt]

Segmental skill dynamics
& \(S_n=(s_{n0},\ldots,s_{nL_n})\)\newline
  \(w_{n\ell}=s_{n\ell}-s_{n,\ell-1}\)\newline
  \(D_{\min}\le w_{n\ell}\le D_{\max}\)\newline
  \(z_n,\pi,P\), with \(P_{kk}=0\)
& Semi-Markov models describe labelled variable-length
  segments~\citep{sarawagi2004semimarkov,kong2016segmental}.
  Options provide a related notion of temporal
  abstraction~\citep{sutton1999between}.
& Boundaries and skill labels are latent; \(\pi\) and \(P\) are
  learned under fixed duration support. Each trace concatenates
  contiguous instances, with state resets at boundaries.
  \(P_{kk}=0\) excludes adjacent same-type instances; contiguity excludes
  interleaved invocations.
\\
\addlinespace[3pt]

Exact path inference and path-marginal structural updates
& \(e_{n,k}(a,b)\), \(\alpha_n(j,k)\)\newline
  \(Z_n(U)=\sum_k\alpha_n(J_n,k)\)\newline
  Length-conditioned trace likelihood:\newline
  \(Z_n(U)/C_{J_n}(\delta_B)\)\newline
  FFBS draws of \((S_n,z_n)\)
& Semi-Markov dynamic programming
  \citep{sarawagi2004semimarkov,kong2016segmental}.
  Here, path marginalization uses recurrent partial-order block
  likelihoods to score structural proposals.
& At fixed global parameters, the recursion sums legal labelled paths
  and FFBS samples their conditional posterior. Structural MH includes
  the marginal score, prior, and proposal corrections. In our
  implementation, every marginal attempt, accepted or rejected, is
  immediately followed by FFBS before path-conditioned updates.
  This does not establish global posterior convergence.
\\
\bottomrule
\end{tabularx}
\end{table*}

% ============================================================================
% ICLR appendix: domain-independent CPA annotation methodology.
% The protocol constructs a domain-specific observation vocabulary.
% No domain-specific corpus counts, dictionary versions, audit rounds,
% or individual CPA names are included.
%
% Requires: amsmath, booktabs, tabularx, array, natbib.
% Uses the manuscript macros \Aset and \vect.
% AUTHOR CHECK comments flag details not specified in the supplied text.
% ============================================================================

\section{Preparing CPA Sequences for RPOS}
\label{app:cpa-methodology}
\label{app:cpa-method-hpop-interface}

\paragraph{Annotation source.}
The CPA annotation protocol and Retail codebook are documented by
\citet{li2026cpa}. We retain here the interface required by RPOS rather
than repeat the vocabulary-development and annotation-audit procedures.
Each occurrence records a CPA label, the first agent event realizing it,
and separate references to action realization and contextual evidence.
Tool results provide context rather than additional agent actions.
Several events may realize one occurrence, and one event may realize
multiple occurrences.

\paragraph{Serialization.}
The stored annotations define the observed sequence
\begin{equation}
  \mathbf{x}^{(n)}
  =\bigl(c_1^{(n)},\ldots,c_{J_n}^{(n)}\bigr)
  \in\Aset^{J_n},
  \label{eq:cpa-method-frozen-sequence}
\end{equation}
where $J_n$ counts CPA occurrences, not raw events. Occurrences are
ordered by their action anchors, with repeated occurrences preserved.
When several occurrences share an anchor, the implementation retains
their recorded annotation order. This is a serialization convention,
not observed precedence within the event. The likelihood conditions on
this sequence; path marginalization sums over skill segmentations and
assignments, not permutations of co-anchored occurrences.

\paragraph{Inputs and latent quantities.}
RPOS uses the serialized CPA labels. Event anchors, provenance, phases,
and confidence metadata are retained for inspection but are not supplied
as skill labels or dependency constraints. The annotation fixes action
labels and occurrence boundaries, not skill-instance boundaries, skill
assignments, or partial orders. Skill supports are specified separately
by the model. Annotation uncertainty is not propagated into inference.

\paragraph{Compact Retail example.}
Training trace T46-3 contains 24 source events and 16 CPA occurrences.
Credential requests at events 2 and 4 remain separate occurrences.
The three order-retrieval calls at events 10, 12, and 14 form one
annotated occurrence anchored at event 10. Event 16 contributes three
occurrences: resolving the request referent, binding a parameter, and
requesting mutation input. Their shared anchor does not establish a
within-message ordering.

% ============================================================================
% Posterior Inference: posterior updates and parallel tempering.
% Reorganized from the user-supplied appendix; mathematical definitions retained.
% Legacy section label app:parallel-tempering still points to the main section.
% Use app:replica-exchange to reference the Parallel Tempering subsection.
% Compatible with direct CPA indexing: c in \Aset_k indexes a template node.
% Requires: amsmath, amssymb, booktabs, tabularx, array.
% Uses existing manuscript macros: \Aset and \vect.
% Preserve the external figure file figures/fig_pt.tex.
% AUTHOR CHECK comments identify unresolved implementation-specific details.
% ============================================================================

\section{Posterior Inference}
\label{app:posterior-inference}
\label{app:parallel-tempering} % Retained for existing section references.

Posterior inference for RPOS combines exact conditional path sampling with
Gibbs and Metropolis--Hastings (MH) updates of the global parameters.
Section~\ref{app:posterior-updates} describes the sampler; active parameters,
proposal scales, and update schedules are specified separately for each experiment.

Let
\[
  \Theta=(U,\theta,\pi,P,\rho),
  \qquad
  \theta=(\beta,\omega,\lambda_{\mathrm{rep}},\lambda_{\mathrm{back}}),
\]
and let the full sampled state, including trace-specific paths, be
\[
  \Omega=(S,z,\Theta)=(S,z,U,\theta,\pi,P,\rho).
\]
Fixed coordinates are omitted from the sampled state and conditioned on
throughout. Thus, when $\theta$ is fixed but $\rho$ is inferred, the
sampled state is
\[
  (S,z,U,\pi,P,\rho).
\]

\subsection{Posterior Updates}
\label{app:posterior-updates}

Define the complete-state \emph{data} log likelihood
\begin{equation}
  \ell_{\mathcal X}(\Omega)
  =\sum_{n=1}^{N}\sum_{\ell=1}^{L_n}
    \log e_{n,z_{n\ell}}(s_{n,\ell-1}+1,s_{n\ell}),
  \label{eq:pt-data-loglik}
\end{equation}
where the block likelihoods are evaluated at the state's $U$ and
$\theta$.

At fixed paths, $\ell_{\mathrm{cond}}(\Theta;S,z)
=\ell_{\mathcal X}(\Omega)$ is the likelihood term in the
path-conditional updates. Path-marginal utility
updates instead use $\ell_{\mathrm{marg}}(U)=\sum_n\log Z_n(U)$, where
$Z_n(U)$ is the semi-Markov forward sum and dependence on the remaining
parameters is suppressed. Table~\ref{tab:posterior-updates} summarizes the
updates, including their proposal corrections and recomputation requirements.

\begin{table*}[t]
\centering
 \caption{\textbf{Posterior update kernels for RPOS.}
  Only parameters inferred in a given experiment are updated;
  fixed parameters, priors, and proposal scales are specified
  with that experiment.
  FFBS and Dirichlet updates are exact conditional draws.
  MH updates include the proposal correction $c_\theta$
  defined below.
  Partial orders and validity states are computed deterministically.
  Rows group updates by object rather than execution order.}
\label{tab:posterior-updates}
\begingroup
\small
\setlength{\tabcolsep}{4pt}
\renewcommand{\arraystretch}{1.10}
\begin{tabularx}{\textwidth}{@{}>{\raggedright\arraybackslash}p{0.105\textwidth}>{\raggedright\arraybackslash}p{0.405\textwidth}>{\raggedright\arraybackslash}X@{}}
\toprule
\textbf{Object} & \textbf{Conditional draw or proposal} & \textbf{Acceptance and recomputation} \\
\midrule
\multicolumn{3}{@{}l}{\textit{Labelled paths and segment-level dynamics}} \\
\addlinespace[2pt]
$S_n,z_n$ & \textbf{Exact FFBS.} Draw the final label with probability $\alpha_n(J_n,k)/Z_n$, then sample preceding boundaries and labels from the forward summands. & Joint conditional draw given $x^{(n)},U,\pi,P,\delta_B,\vartheta,\epsilon$. No accept/reject step. \\
\addlinespace[3pt]
$\pi$ & \textbf{Dirichlet Gibbs.} $\pi\sim\operatorname{Dir}(a^\pi+c^{\mathrm{init}})$. & $c^{\mathrm{init}}$ counts the first segment label of each current trace. \\
\addlinespace[3pt]
$P_{h,-h}$ & \textbf{Row-wise Dirichlet Gibbs.} $P_{h,-h}\sim\operatorname{Dir}(a^P_{h,-h}+C_{h,-h})$; $P_{hh}=0$. & $C_{h,-h}$ counts transitions between successive sampled skill instances. \\
\midrule
\multicolumn{3}{@{}l}{\textit{Reusable structure: two distinct utility-update kernels}} \\
\addlinespace[2pt]
$U_{k,r}$ & \textbf{Path-conditional MH.} $\boldsymbol U'_{k,r}=\boldsymbol U_{k,r}+\sigma_U\boldsymbol\xi$, $\boldsymbol\xi\sim\mathcal N(\boldsymbol 0,I_d)$; $\sigma_U=0.5$ and $c_U=0$. & Log ratio: $\Delta\ell_{\mathrm{cond}}+\Delta\log p(U_k\mid\rho)$. Recompute $H'_k=h(U'_k)$ and replay all current $k$-blocks, each from $\boldsymbol q_0=\boldsymbol 0$. \\
\addlinespace[3pt]
$U_{k,r}$ & \textbf{Path-marginal MH.} Use the same symmetric row proposal; $c_U=0$. & Log ratio: $\Delta\ell_{\mathrm{marg}}+\Delta\log p(U_k\mid\rho)$. Recompute affected block scores and forward sums without using stored paths. \textbf{Immediately redraw all paths by FFBS after acceptance or rejection.} \\
\midrule
\multicolumn{3}{@{}l}{\textit{Recurrent parameters and utility correlation}} \\
\addlinespace[2pt]
$\beta$,\newline $\lambda_{\mathrm{rep}}$,\newline $\lambda_{\mathrm{back}}$ & \textbf{Separate log-scale MH updates.} For each positive scalar $\theta$, $\theta'=\theta e^{s_\theta\xi}$, $\xi\sim\mathcal N(0,1)$; $c_\theta=\log\theta'-\log\theta$. Each has prior $\operatorname{Gamma}(2,2)$, shape rate. & Log ratio: $\Delta\ell_{\mathrm{cond}}+\Delta\log p(\theta)+c_\theta$. Re-score the corresponding progress, repetition or disruption weights in current blocks. The feature cache at fixed $(U,\omega)$ remains valid; no validity replay. \\
\addlinespace[3pt]
$\omega$ & \textbf{Random-walk MH on $\mathbb R$.} $\omega'=\omega+s_\omega\xi$, $\xi\sim\mathcal N(0,1)$; $c_\omega=0$. Prior $\mathcal N(0,2^2)$. & Log ratio: $\Delta\ell_{\mathrm{cond}}+\Delta\log p(\omega)$. Replay each current block from $\boldsymbol q_0=\boldsymbol 0$ and rebuild its validity-dependent features. \\
\addlinespace[3pt]
 $\rho$\newline (if active)
  & \textbf{Discrete Gibbs on a fixed grid.}
    Let $\{\rho_i\}_{i=1}^{399}$ be equally spaced on
    $[0.0025,0.9975]$, with prior masses
    $p_i\propto f_{\mathrm{Beta}(1,1/6)}(\rho_i)$.
    Form
    $w_i\propto p(U\mid\rho_i)p_i$ and normalize.
    Draw $I\sim\operatorname{Categorical}(\boldsymbol w)$,
    then set $\rho=\rho_I$.
  & Exact conditional draw under the discrete-grid prior;
    no MH correction or accept/reject step.
    Here
    $p(U\mid\rho)=
      \prod_{k,r}\mathcal N_d
      (\boldsymbol U_{k,r};\boldsymbol 0,\Sigma_\rho)$,
    where
    $\Sigma_\rho=(1-\rho)I_d+
      \rho\boldsymbol 1\boldsymbol 1^\top$.
    No block likelihoods or validity states need recomputation.
  \\
\midrule
$H,\boldsymbol q$ & \textbf{Deterministic.} $H=h(U)$; compute $\boldsymbol q_u$ by replaying the observed block from $\boldsymbol q_0=\boldsymbol 0$. & Derived from the utilities, $\omega$, and the block's role sequence. No separate posterior draw. \\
\bottomrule
\end{tabularx}
\vspace{3pt}
\begin{minipage}{\textwidth}
\footnotesize
\textit{Notation.} $\Delta f=f_{\mathrm{proposed}}-f_{\mathrm{current}}$; $c_\theta=\log q(\theta\mid\theta')-\log q(\theta'\mid\theta)$ is added once to the log target ratio. MH accepts with probability $\min\{1,\exp(\log R)\}$. Here $\ell_{\mathrm{cond}}$ is the complete-state data log likelihood and $\ell_{\mathrm{marg}}(U)=\sum_n\log Z_n(U)$. The three positive scalars are updated individually, not as one joint proposal. 
\end{minipage}
\endgroup
\end{table*}

% AUTHOR CHECK: The supplied text does not specify whether Gamma(2,2)
% is shape--rate or shape--scale. Retain the implemented prior and state
% its convention in the model specification; do not choose one editorially.
% The log-scale proposals apply only to strictly positive, continuously
% inferred parameters, not fixed zeros or discrete-parameter experiments.

\paragraph{Discrete prior for the correlation update.}
The grid update in Table~\ref{tab:posterior-updates} uses a discrete
prior, not a continuous Beta full conditional. On the fixed grid
$\mathcal G=\{\rho_i\}_{i=1}^{399}$ in
$[2.5\times10^{-3},1-2.5\times10^{-3}]$, define
\begin{equation}
  p_{\mathrm g}(\rho_i)
  =\frac{f_{\operatorname{Beta}(1,1/6)}(\rho_i)}
         {\sum_{j=1}^{399}f_{\operatorname{Beta}(1,1/6)}(\rho_j)},
  \qquad
  w_i=\frac{p(U\mid\rho_i)p_{\mathrm g}(\rho_i)}
             {\sum_{j=1}^{399}p(U\mid\rho_j)p_{\mathrm g}(\rho_j)}.
  \label{eq:rho-grid-conditional}
\end{equation}
The Gaussian prior is evaluated as
\[
  p(U\mid\rho)
  =\prod_{k=1}^{K}\prod_{c\in\Aset_k}
    \varphi_d(\vect U_{k,c};\vect0,\Sigma_\rho),
  \qquad
  \Sigma_\rho=(1-\rho)I_d+\rho\vect1_d\vect1_d^\top,
\]
where $\varphi_d$ denotes the multivariate normal density.
Normalize the weights in the log domain and draw the grid index.
This is exact for the stated discrete prior, not a continuous truncated
Beta prior. Each experiment must identify its actual prior specification.

\section{Evaluation Metrics and Reporting Conventions}
\label{sec:evaluation-metrics}

\paragraph{Reference correctness.}
We compare forward normalizers and marginals with exhaustive calculations,
FFBS frequencies with the exact path posterior using total-variation
distance, and composed transitions with finite-state stationarity checks.
These assess implementation correctness, not recovery or convergence
(Appendix~\ref{app:reference-validation}).

\paragraph{Structure recovery.}
We report exact-library retained-draw frequency, closure Hamming distance,
and relation and incomparable-pair $F_1$ where applicable. Canonicalization
and recovery-only alignment respect fixed action supports and priors.
The alignment and aggregation rules are specified per experiment.

\paragraph{Segmentation and assignments.}
Boundary recovery uses AUROC and Brier score; occurrence partitions use
ARI and recovery-aligned accuracy. Co-clustering Brier scores use the
specified occurrence-pair set and distinguish same-instance from
same-type membership. Brier improvement alone does not establish
calibration.

\paragraph{Predictive performance.}
Held-out negative log likelihood per CPA occurrence is
\[
  \operatorname{NLL}_{\mathrm{occ}}
  =
  -\frac{
    \sum_{n\in\mathcal D_{\mathrm{test}}}
    \log\widehat p(\vect x^{(n)}\mid J_n,\mathcal D_{\mathrm{train}})
  }{
    \sum_{n\in\mathcal D_{\mathrm{test}}}J_n
  }.
\]
MCMC-based predictors average complete-trace probabilities over
the retained draws specified by each protocol before taking
logarithms. Differentiable predictors condition on a fitted global
state; across-start summaries average NLLs rather than probabilities.
Aggregation across fitted runs, tasks, and workflows follows each
experiment's protocol. Scoring marginalizes labelled
paths and retains the length-dependent normalizer. Task/workflow
aggregation and paired bootstrap $95\%$ intervals follow each experiment's
protocol. Across-run standard deviations are not confidence intervals;
intervals conditional on fixed fits exclude refitting uncertainty.

\paragraph{Parameter recovery.}
We report posterior means, standardized errors, correlations, and
inclusion of generating values in $50\%$, $80\%$, $90\%$, and $95\%$
credible intervals. Single-dataset inclusion is not repeated-simulation
coverage. Generating-parameter predictions are scale references, not bounds.

\paragraph{Convergence.}
We report available rank-normalized split $\widehat R$, bulk and tail
ESS, and Monte Carlo standard errors using symmetry-respecting numerical
summaries.  Failed diagnostics restrict conclusions to finite-run evidence; stable
or constant summaries do not establish global convergence.

\paragraph{External and real-data evaluation.}
TaskBench supports structure recovery, held-out prediction, and AUROC
for legal versus dependency-violating executions. Retail lacks reference
skill boundaries and libraries, so evaluation concerns prediction, reuse,
uncertainty, and stability. Qualitative skill cards and external
procedural-constraint audits do not establish latent-skill recovery.

\subsection{CompILE-CPA Baseline}
\label{app:compile}

CompILE~\citep{kipf2019compile} learns segment boundaries and
reusable latent codes from unsegmented demonstrations. We adapt
its official implementation to CPA sequences, using categorical
codes without environment states or ground-truth segmentation.
We distinguish the learned model, CompILE-CPA, from the separate
semi-Markov model used for prediction, CompILE-CPA+SM.

\paragraph{Segmentation and recognition.}
For a trace of length $J$, an ordered segmentation with $M$
available slots is written as
\begin{equation}
  1=b_0\leq b_1\leq\cdots\leq b_M=J+1,
  \qquad z_i\in\{1,\ldots,K_{\mathrm C}\}.
  \label{eq:compile-boundaries-codes}
\end{equation}
Segment $i$ contains positions $b_{i-1},\ldots,b_i-1$;
coincident boundaries represent an empty segment.
The slot budget $M$ limits the number of segment instances,
whereas $K_{\mathrm C}$ counts reusable code types.

A shared 32-unit LSTM has separate boundary and code heads.
Its hidden and cell states are masked using preceding boundary
distributions. Raw boundary predictions need not be ordered:
slot $i$ uses $[\max_{0\leq j<i}b_j,b_i)$ and is empty when
its end does not exceed its start. Deterministic decoding
retains the resulting nonempty segments.

The per-trace slot budget is
$M_J=\max\{1,\lfloor J/w_{\min}\rfloor\}$, with values given in
Table~\ref{tab:compile-executed-settings}. This budget does not
impose the hard duration constraints used by the separate
predictive scorer. Native recognition also allows adjacent
instances with the same code.

\paragraph{CPA block decoder.}
Unlike the original state-conditioned imitation policy,
CompILE-CPA predicts action labels using a first-order decoder.
Each code $k$ has an initial-action distribution $B_k$ and
transition matrix $T_k$, shared across segments and traces.
For a nonempty block with exclusive end position $b$,
\begin{equation}
  e_k(x_{a:b-1})
  =
  B_k(x_a)
  \prod_{t=a+1}^{b-1}T_k(x_{t-1},x_t).
  \label{eq:compile-cpa-block}
\end{equation}
The decoder resets to $B_k$ at each block start. Categorical
rows use smoothing $\epsilon=0.02$.

\paragraph{Training and batching.}
We train with Adam at learning rate $10^{-3}$ and
Gumbel--Softmax temperatures of $1$ for boundaries and codes.
The objective combines reconstruction with code and boundary
KL penalties, each weighted by $0.1$.

For Retail and the joint-recurrent synthetic study, each update
samples 16 training traces without replacement. These fits
optimize all encoder and decoder parameters without gradient
clipping, using one CPU thread and float64 precision.
For initialization seed $s$, minibatch sampling and Gumbel draws
use seeds $s+10{,}000$ and $s+20{,}000$, respectively.

For TaskBench, each update samples
$\min(16,n_{\mathrm{train}})$ traces uniformly without replacement
from the workflow's training set. With six training traces,
every update uses all six once, in randomly permuted order.
With 24 traces, each update samples a subset of 16.
Sampling is repeated at each update, so traces may be reused
across updates.

\paragraph{Stopping and checkpoint selection.}
Retail and joint-recurrent synthetic fits have both update and
wall-clock limits
(Table~\ref{tab:compile-executed-settings}).
TaskBench uses 5,000 updates without a wall-clock limit;
all 288 fits in the 48-workflow experiment completed this budget.
We retain the last completed update, without selecting checkpoints
by training loss, development NLL, or recovery metrics.
These stopping budgets do not establish convergence.

\paragraph{Timing.}
For the timed studies, the stopping clocks include preparation,
optimization, and in-loop checkpoints. Time limits are checked
between updates, so an update and its associated checkpointing
may finish after the limit.

Retail terminal exports are timed separately from the optimization
loop. Training-only composition estimation is included in the
final-export time and reported as a component, not an additional
cost. The joint-recurrent synthetic runner includes terminal
exports and training-only composition estimation in its recorded
total fitting time, including any overrun.

\begin{table}[t]
\centering
\small
\setlength{\tabcolsep}{3pt}
\caption{\textbf{CompILE-CPA settings.}
The Retail column describes the $K_{\mathrm C}=5$ configuration.
Duration constraints apply only to +SM scoring.
TaskBench counts are per workflow in the 48-workflow experiment,
which provides 3,456 held-out traces in total.}
\label{tab:compile-executed-settings}
\begin{tabular*}{\linewidth}{@{\extracolsep{\fill}}llll@{}}
\toprule
Setting & Retail & Joint synthetic & TaskBench \\
\midrule
Action vocabulary size $R$
& $24$ & $5$ & $4$--$7$ \\

Codebook size $K_{\mathrm C}$
& $5$ & $3$ & $3$ \\

Segment-slot budget $M_J$
& $\max(1,\lfloor J/2\rfloor)$
& $\max(1,\lfloor J/3\rfloor)$
& $J$ \\

+SM segment widths
& $2$--$12$ & $3$--$12$ & $1$--$12$ \\

Training traces
& $372$ & $100$ & $6$ or $24$ \\

Training occurrences
& $5{,}981$ & $3{,}600$ & Varies by workflow \\

Evaluation traces
& $64$ (development) & $45$ (held-out) & $72$ (held-out) \\

Evaluation occurrences
& $1{,}104$ & $1{,}608$ & Varies by workflow \\

Fitting seeds
& $11,29,47$ & $11,29,47,71$ & $11,29,47$ \\

Batch size
& $16$ & $16$ & $\min(16,n_{\mathrm{train}})$ \\

Per-fit update limit
& $20{,}000$ & $6{,}000$ & $5{,}000$ \\

Per-fit wall-clock limit
& $3{,}600$\,s & $900$\,s & None \\
\bottomrule
\end{tabular*}
\end{table}

\paragraph{Normalized sequence prediction.}
CompILE-CPA+SM combines the learned block decoder with a
separate semi-Markov composition model. We estimate the initial
code probabilities $\pi$ and transition probabilities $P$ from
deterministic training recognition paths after removing empty
segments, using a pseudocount of $0.5$ per supported category.
For transition estimation, same-code transitions are excluded
and each row is normalized over off-diagonal entries, imposing
$P_{kk}=0$. This restriction applies to the scorer, not to
native recognition.

The scorer sums exactly over all labelled segmentations allowed
by the study-specific duration constraints, using the block
likelihood in Equation~\eqref{eq:compile-cpa-block} and the
normalized segmentation prior
\[
  p(S\mid J,\delta_B)
  =
  \frac{\delta_B^{L-1}(1-\delta_B)^{J-L}}
       {C_J(\delta_B)},
  \qquad \delta_B=0.15,
\]
for a legal segmentation $S$ with $L$ nonempty blocks.
Here, $C_J$ sums the numerator over all legal segmentations.
Decoder and composition parameters remain fixed during evaluation;
the recognition network is not used for predictive scoring.
NLL is the summed negative trace log probability divided by the
total number of CPA occurrences, with aggregation across fits
and workflows specified by each experiment.
The duration constraints and composition prior are additional
modelling choices, so this score is neither the original CompILE
likelihood nor its training objective.

\paragraph{Recovery metrics and comparison scope.}
The primary synthetic comparison derives boundary $F_1$ and
occurrence-marginal ARI from the exact +SM conditional path
marginals. Metrics from native deterministic recognition are
reported separately. CompILE-CPA represents skills through
categorical codes and first-order decoders, not partial-order
graphs, so relation $F_1$ is not applicable.
Both methods learn representations shared across traces, but
their model families, capacities, objectives, and inference
procedures differ. This comparison therefore does not isolate
the effect of partial versus total orders.

\section{Synthetic Validation}
\label{app:synthetic-validation}

These results complement the path-marginalization comparison in
Section~\ref{sec:joint-recovery}. Oracle recovery, joint recurrent
recovery, and transfer use separate model-matched corpora.

\subsection{Reference-Based Validation}
\label{app:reference-validation}

Forward probabilities and marginals agree with exhaustive path sums
to floating-point precision (Table~\ref{tab:reference-validation}).
The composed MH--FFBS transition preserves the enumerated target;
inserting a path-conditioned update before the refresh produces
a detectable stationarity error.

\begin{table}[t]
\centering
\small
\setlength{\tabcolsep}{4pt}
\caption{\textbf{Implementation checks.} Maximum absolute differences,
except FFBS total-variation distance from $10^5$ draws.}
\label{tab:reference-validation}
\begin{tabular*}{\linewidth}{@{\extracolsep{\fill}}llr@{}}
\toprule
Quantity & Reference & Difference \\
\midrule
Forward log normalizer & Exhaustive path sum & $8.88\times10^{-16}$ \\
Boundary marginals & Exhaustive path sum & $4.9\times10^{-17}$ \\
Skill-label marginals & Exhaustive path sum & $5.6\times10^{-16}$ \\
FFBS path distribution & Exact path posterior & $2.39\times10^{-3}$ TV \\
Recurrent block likelihood & Independent replay & $<10^{-9}$ \\
Path-marginal MH + FFBS & Exact joint target & $2.2\times10^{-16}$ \\
Stale-path negative control & Exact joint target & $2.9\times10^{-3}$ \\
\bottomrule
\end{tabular*}
\end{table}

\subsection{Oracle Component Recovery}
\label{app:oracle-recovery}

On a separate matched corpus, supplying the generating library,
execution parameters, and $(\pi,P)$ gives held-out boundary AUROC
$0.966$. Conversely, supplying the generating training paths,
execution parameters, and $\rho$ yields exact library recovery in
every retained draw (Table~\ref{tab:oracle-recovery}). The latter
NLL averages block log losses over retained structure draws using
true held-out boundaries and skill labels, not marginalized paths.

\begin{table}[t]
\centering
\small
\setlength{\tabcolsep}{5pt}
\caption{\textbf{Oracle recovery.} The two conditions use the same
oracle-study corpus. NLL is in nats per CPA occurrence.}
\label{tab:oracle-recovery}
\begin{tabular*}{\linewidth}{@{\extracolsep{\fill}}lr@{}}
\toprule
Metric & Result \\
\midrule
\multicolumn{2}{@{}l}{\textit{Known structures: infer $(S,z)$}} \\
Boundary AUROC, all / held-out traces & $0.956\,/\,0.966$ \\
Boundary ECE, pooled (oracle model) & $0.008$ \\
Occurrence-level modal accuracy & $0.898$ \\
Per-trace assignment ARI & $0.747$ \\
Correct MAP segment count & $70.3\%$ \\
Exact MAP labelled path & $20.7\%$ \\
Median probability of the generating path & $0.048$ \\
\midrule
\multicolumn{2}{@{}l}{\textit{Known paths: infer $H$}} \\
Closure / incomparable-pair $F_1$ & $1.000\,/\,1.000$ \\
Exact-library retained-draw frequency & $1.000$ \\
Held-out oracle-path block-emission NLL & $1.0772$ \\
Antichain / total-order NLL & $1.7528\,/\,4.0398$ \\
\bottomrule
\end{tabular*}
\end{table}

\subsection{Joint Recovery with Unknown Execution Parameters}
\label{app:full-recurrent}

On a new corpus of 100 training and 45 held-out traces, we infer
$(S,z,U,\pi,P,\beta,\omega,\lambda_{\mathrm{rep}},\lambda_{\mathrm{back}})$,
keeping $K,\rho,\delta_B,\epsilon$, the vocabulary, and action
supports fixed. Four chains each use 50,000 warm-up and 100,000
production sweeps, retaining 20,000 draws per chain.

The generating library is modal in every chain and occurs in
$79{,}569/80{,}000$ retained draws ($99.46\%$). Its aligned modal
closure has relation and incomparable-pair $F_1=1.000$ and Hamming
distance $0/60$. Composition errors are
$\operatorname{TV}(\pi,\pi^\star)=0.0495$ and
$\lVert P-P^\star\rVert_F=0.0921$.
Normalized held-out NLL is $1.3140$, versus $1.3136$ for the
generating parameters and $1.3137$ with oracle training paths;
all three predictors marginalize held-out paths. The joint-minus-generating
paired difference is $0.0149$ nats per trace
($95\%$ interval $[-0.0727,0.0924]$).

All four $95\%$ execution-parameter intervals contain their
generating values (Table~\ref{tab:full-recurrent-parameters}).
The correlation between $\beta$ and $\lambda_{\mathrm{rep}}$ is
$0.787$, and remains $0.705$ when generating paths, structure,
and composition are supplied.

\begin{table}[t]
\centering
\small
\setlength{\tabcolsep}{3pt}
\caption{\textbf{Execution-parameter recovery.} Retained-draw means
and SDs on one corpus. $E_{\mathrm{std}}=(\mathrm{mean}-\mathrm{truth})/\mathrm{SD}$.
Y/N records truth inclusion, not repeated-simulation coverage.
Width ratios compare joint and oracle-conditioned $95\%$ intervals.}
\label{tab:full-recurrent-parameters}
\begin{tabular*}{\linewidth}{@{\extracolsep{\fill}}lrrrrcc@{}}
\toprule
Parameter & Truth & Mean & SD & $E_{\mathrm{std}}$
& \shortstack{Inclusion\\$50/80/90/95\%$} & \shortstack{Width\\ratio} \\
\midrule
$\beta$ & $1.5000$ & $1.5575$ & $0.1135$ & $+0.51$ & Y/Y/Y/Y & $1.27$ \\
$\omega$ & $1.7346$ & $1.4906$ & $0.2563$ & $-0.95$ & N/Y/Y/Y & $1.11$ \\
$\lambda_{\mathrm{rep}}$ & $0.8000$ & $0.9237$ & $0.0722$ & $+1.71$ & N/N/N/Y & $1.20$ \\
$\lambda_{\mathrm{back}}$ & $0.2500$ & $0.2407$ & $0.0568$ & $-0.16$ & Y/Y/Y/Y & $1.11$ \\
\bottomrule
\end{tabular*}
\end{table}

\paragraph{Predictive checks and diagnostics.}
Four of six behavioural summaries fall within the reported predictive
intervals; mean segment length and revisitations per block do not.
Execution-parameter diagnostics satisfy $\widehat R\leq1.006$
and bulk ESS $\geq1130$, but structural criteria are not met
(Table~\ref{tab:full-recurrent-gate}) and path diagnostics are
unavailable. Recovery frequencies remain finite-run summaries.

\begin{table}[t]
\centering
\small
\setlength{\tabcolsep}{4pt}
\caption{\textbf{Structural diagnostics.} Production draws.
The final row uses arbitrary numerical category codes and is
not a coding-independent library ESS.}
\label{tab:full-recurrent-gate}
\begin{tabular*}{\linewidth}{@{\extracolsep{\fill}}lrrr@{}}
\toprule
Summary & $\widehat R$ & Bulk ESS & Tail ESS \\
\midrule
\texttt{total\_relations} & $1.0222$ & $95.1$ & -- \\
\texttt{sorted\_relation\_counts[1]} & $1.0180$ & $116.2$ & -- \\
\texttt{sorted\_relation\_counts[2]} & $1.0222$ & $95.0$ & -- \\
Library category code (historical) & $1.0221$ & $95.6$ & $95.0$ \\
\bottomrule
\end{tabular*}
\end{table}

\subsection{Frozen-Model Transfer to Unseen Skill Compositions}
\label{app:frozen-transfer}

Five independently generated RPOS libraries each contain three
skills over five shared CPA labels ($d=2$, $\rho=0.5$).
Each provides 120 training traces using the six $i\to j\to i$
compositions ($i\ne j$), plus 60 familiar and 60 unseen test
traces; unseen compositions use distinct $i\to j\to k$ triples.
All adjacent transitions occur in training. Segment lengths are
3--12 and matched across splits, with no shared complete action
sequences. Non-oracle models receive neither boundaries nor
skill labels, and all parameters are frozen at test time.

\paragraph{Fitting and scoring.}
RPOS and total-order RPOS use four 20,000-sweep chains, discarding
1,000 sweeps and thinning by five. Total-order RPOS ($d=1$)
changes both structural support and prior. Two-stage RPOS fixes
SEQ-HSMM training MAP paths; the oracle fixes true training paths.
These controls use 4,000 sweeps, discard 500, and thin by five.
Prediction marginalizes test paths and retains $C_J$.
Complete-trace probabilities are averaged before taking logs,
using 100 draws per MCMC chain and equal weights across chains
or optimization seeds. NLL is occurrence-weighted within each
library and averaged equally across libraries. Paired intervals
use 10,000 library-bootstrap resamples and exclude MCMC error.

\begin{figure}[t]
\centering
\includegraphics[width=\linewidth]{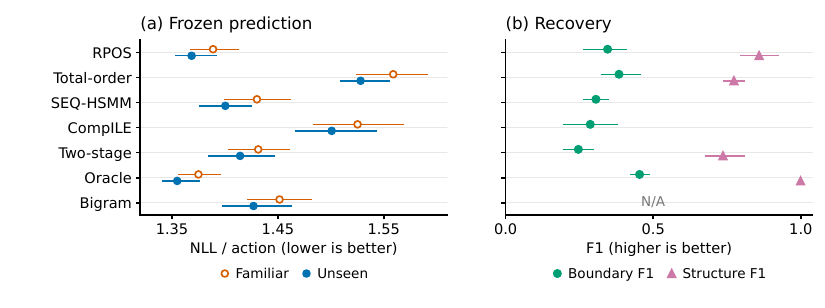}
\caption{\textbf{Frozen prediction and recovery.}
Means and $95\%$ library-bootstrap intervals. Recovery uses unseen
boundary $F_1$ and source closure $F_1$, with source-only label
alignment. Missing markers denote unavailable results;
intervals exclude MCMC error.}
\label{fig:frozen-transfer}
\end{figure}

RPOS has lower unseen NLL than every non-oracle baseline on all
five libraries (Table~\ref{tab:frozen-transfer-results}).
Its source closure $F_1$ is $0.8588$ and unseen assignment
accuracy is $0.7629$, using source-only label alignment.
Unseen boundary $F_1$ is $0.3455$, versus $0.3841$ for total-order
RPOS; its paired difference from SEQ-HSMM includes zero
(Figure~\ref{fig:frozen-transfer}). Differences between methods'
familiar-to-unseen NLL changes are also unresolved.

\begin{table}[t]
\centering
\small
\setlength{\tabcolsep}{2pt}
\caption{\textbf{Prediction without retraining.}
Mean NLL in nats per action across five libraries.
$\Delta=$ unseen minus familiar NLL; $D=$ RPOS minus comparator
on unseen compositions. Intervals are paired $95\%$
library-bootstrap intervals.}
\label{tab:frozen-transfer-results}
\begin{tabular*}{\linewidth}{@{\extracolsep{\fill}}lrrrrl@{}}
\toprule
Method & Familiar & Unseen & $\Delta$ & $D$ & $95\%$ interval for $D$ \\
\midrule
RPOS & $1.3888$ & $1.3685$ & $-0.0202$ & -- & -- \\
Total-order RPOS & $1.5590$ & $1.5281$ & $-0.0308$ & $-0.1596$ & $[-0.1687,-0.1474]$ \\
SEQ-HSMM & $1.4302$ & $1.4003$ & $-0.0299$ & $-0.0318$ & $[-0.0447,-0.0189]$ \\
CompILE-CPA+SM & $1.5253$ & $1.5008$ & $-0.0244$ & $-0.1323$ & $[-0.1541,-0.1125]$ \\
Two-stage & $1.4314$ & $1.4143$ & $-0.0171$ & $-0.0458$ & $[-0.0768,-0.0222]$ \\
Oracle-trained & $1.3750$ & $1.3549$ & $-0.0201$ & $+0.0136$ & $[+0.0104,+0.0169]$ \\
Bigram & $1.4516$ & $1.4270$ & $-0.0246$ & $-0.0584$ & $[-0.0746,-0.0431]$ \\
\bottomrule
\end{tabular*}
\end{table}

% Short replacement for the integrated TaskBench appendix.
% Requires: amsmath, amssymb, booktabs.
% Replace the previous TaskBench appendix; do not include both files.
% Section/table labels are retained. Tables merge the same comparisons;
% only redundant seen-NLL display columns are omitted (archived below).
% Numerical gaps and contrasts are copied, not recomputed from rounded means.

\section{TaskBench Workflow Evaluation}
\label{app:taskbench-multijump-data}
\label{app:taskbench-workflows}

\subsection{Data and Fitting}
\label{app:taskbench-protocol}

We use 48 TaskBench Multimedia workflows (4--7 actions; 193 incomparable
pairs; underlying undirected graphs are forests). Each is fitted separately
with one skill ($K=1$) and each complete trace as one known instance.
RPOS infers structure and execution parameters, not segmentation.
Learners receive only action identities and sequences. The intersection
follow-up reuses existing data and compatible fits, without evaluating
independently sampled training.

An independent version-tracking simulator requires valid, current inputs.
Normal traces have no returns; recurrent traces have 4--8. Benign returns
preserve outputs; repair traces include at least two invalidations and one
preserving return, and may interrupt unfinished repairs. Execution ends
with all returns completed and outputs valid. Nested training sets contain
two or eight traces per condition ($n=6,24$). Gold-guided first-occurrence
orders cover both directions of every incomparable pair: training is
coverage-controlled, not IID. Independent random streams generate 3,456
held-out traces, 24 per workflow and condition.

Recurrent models use $d=3$, $\rho=0.5$, $\beta=0$, $\epsilon=0.02$,
$\lambda_{\mathrm{back}}=0.5$, and a uniform prior on
$\theta=(\kappa,\lambda_{\mathrm{rep}})\in
\mathcal G=\{0.25,0.75,1\}\times\{1,3,6\}$.
Here $\kappa$ controls invalidation and scales return cost; the ablation
fixes $\kappa=0$ with the same repetition prior. Endpoints are evaluated
directly. CompILE-CPA+SM and SEQ-HSMM use three segment types,
first-order block emissions, widths 1--12, and seeds 11, 29, 47.
CompILE uses a 32-unit masked LSTM and 5,000 Adam updates at $10^{-3}$;
SEQ-HSMM uses MAP-EM, Dirichlet$(1.5)$ priors, and at most 200 iterations.
Bigram and IID integrate Dirichlet$(0.5)$ predictions.
No evaluation-based seed or checkpoint selection is used.

\subsection{First-Occurrence Intersection Controls}
\label{app:taskbench-intersection}

For training set $\mathcal D_n$, let $t_x(a)$ be action $a$'s first
position in trace $x$. Intersection retains precedence shared by all traces:
\begin{equation}
 (a,b)\in\widehat H
 \iff a\neq b\ \text{ and }\ t_x(a)<t_x(b)
       \quad\text{for all }x\in\mathcal D_n.
 \label{eq:taskbench-intersection}
\end{equation}
Missing actions trigger a completeness failure. The intersection is a
strict partial order without thresholding. Valid first-occurrence orders
preserve true relations; two-way coverage excludes false ones, guaranteeing
exact closure recovery in the recurrent study. The violation score
$s_{\mathrm{int}}(x)=-\sum_{(a,b)\in\widehat H}
\mathbf1\{t_x(a)>t_x(b)\}$ ranks repeat-free sequences but has no NLL.

Intersection+RFS uses the same recurrent frontier-state likelihood with
$\widehat H$ fixed. Execution weights are fitted from training data only:
\begin{align}
 w_\theta &\propto p(\theta)\prod_{x\in\mathcal D_n}
                 p(x\mid |x|,\widehat H,\theta),
 \qquad \sum_{\theta\in\mathcal G}w_\theta=1,
 \label{eq:taskbench-intersection-weights}\\
 p(x\mid |x|,\mathcal D_n,\widehat H)
   &=\sum_{\theta\in\mathcal G}w_\theta
       p(x\mid |x|,\widehat H,\theta).
 \label{eq:taskbench-intersection-predictive}
\end{align}
The nine settings are enumerated exactly (three for $\kappa=0$), without
reusing RPOS parameter estimates. Log-sum-exp calculations average
probabilities before logarithms. RFS normalizes over all strings of the
given length, without a segmentation normalizer or restriction to legal
orders. Segmental baselines retain their own length normalizers.

\subsection{Recovery and Recurrent Prediction}
\label{app:taskbench-v3-results}

NLL is occurrence-weighted within workflow/condition, then averaged equally
across workflows. Prediction averages complete-trace probabilities over
RPOS draws or three baseline fits. RPOS graphs use a $1/3$ threshold,
descending-probability insertion with cycle rejection and node-index ties,
then closure. Intersection recovers all closures and predicts better at
$n=6$; at $n=24$, paired differences are below $0.00005$ nats/action
in magnitude and their intervals include zero (Tables~\ref{tab:taskbench-v3-prediction}
and~\ref{tab:taskbench-intersection-contrasts}). Invalidation helps repair
but harms benign-repeat prediction. A $1/2$ threshold or whole-graph mode
reduces RPOS's $n=6$ recovery to $46/48$; other counts are unchanged.

\begin{table}[tbp]
\centering
\caption{\textbf{Recurrent study on 48 workflows.}
(a) Exact closure counts, mean relation $F_1$, and mean directed errors.
(b) Length-conditioned NLL/action, averaged equally over workflows;
Repeat denotes benign repetition.}
\label{tab:taskbench-intersection-recovery}
\label{tab:taskbench-v3-prediction}
\label{tab:taskbench-intersection-prediction}
\begingroup\footnotesize
\setlength{\tabcolsep}{3pt}
\begin{tabular*}{\linewidth}{@{\extracolsep{\fill}}lrrrrrr@{}}
\toprule
 & \multicolumn{3}{c}{$n=6$} & \multicolumn{3}{c}{$n=24$}\\
\cmidrule(lr){2-4}\cmidrule(lr){5-7}
\multicolumn{7}{@{}l}{\textit{(a) Closure recovery}}\\
Method & Exact & $F_1$ & Errors & Exact & $F_1$ & Errors\\
\midrule
RPOS & $47/48$ & $0.9981$ & $0.0208$ & $48/48$ & $1.0000$ & $0.0000$ \\
RPOS, $\kappa=0$ & $48/48$ & $1.0000$ & $0.0000$ & $48/48$ & $1.0000$ & $0.0000$ \\
Intersection & $48/48$ & $1.0000$ & $0.0000$ & $48/48$ & $1.0000$ & $0.0000$ \\
\midrule
\multicolumn{7}{@{}l}{\textit{(b) Predictive NLL}}\\
Method & Normal & Repeat & Repair & Normal & Repeat & Repair\\
\midrule
RPOS & $0.6906$ & $1.3044$ & $1.2814$ & $0.6886$ & $1.2856$ & $1.2713$ \\
RPOS, $\kappa=0$ & $0.7094$ & $1.2559$ & $1.3590$ & $0.7142$ & $1.2386$ & $1.3433$ \\
Intersection+RFS & $0.6654$ & $1.2950$ & $1.2708$ & $0.6886$ & $1.2855$ & $1.2713$ \\
Intersection+RFS, $\kappa=0$ & $0.6837$ & $1.2433$ & $1.3498$ & $0.7143$ & $1.2386$ & $1.3433$ \\
CompILE-CPA+SM & $1.0334$ & $1.5878$ & $1.4769$ & $0.9534$ & $1.6010$ & $1.4398$ \\
SEQ-HSMM & $1.0776$ & $1.4223$ & $1.3657$ & $0.9645$ & $1.4094$ & $1.3263$ \\
Bigram & $1.0961$ & $1.5189$ & $1.4010$ & $1.0154$ & $1.4734$ & $1.3374$ \\
IID & $1.5747$ & $1.5246$ & $1.5353$ & $1.5472$ & $1.5089$ & $1.5178$ \\
\bottomrule
\end{tabular*}
\endgroup
\end{table}

\subsection{Generalization to Unseen Ordering Combinations}
\label{app:taskbench-compositional-generalization}

Thirty workflows admit two incomparable pairs with four legal joint
orientations. One combination is withheld; each other combination supplies
two or eight training draws ($n=6,24$). Nested draws are sampled
\emph{with replacement} from the uniform-ready-action scheduler,
conditioned on the combination and reserved training support. All traces
are complete and repeat-free; $n$ counts multiplicity, with 3--5 and 3--7
distinct strings, respectively.

Seen tests reserve disjoint strings from training combinations with spare
support; unseen tests cover the withheld combination's full legal support.
Both categories are enumerated and weighted by the scheduler's conditional
probabilities, not uniformly over permutations. Nearest-Kendall invalid controls preserve
both selected orientations and violate exactly one true relation; ties
share the base order's weight. NLL uses expected log loss per action;
weighted AUROC gives half credit to ties. Both average workflows equally.
Total-order RFS (the total-order RPOS control) exactly integrates all $m!$
labelled total orders and nine execution settings under a uniform joint
prior, with weights fitted to training likelihoods.

\begin{table}[tbp]
\centering
\caption{\textbf{Ordering-combination prediction.} NLL is per action;
$\Delta$ is unseen minus seen NLL. AUROC ranks unseen valid orders above
invalid controls. Metrics use scheduler weights and equal workflow averages.}
\label{tab:taskbench-compositional-full}
\label{tab:taskbench-intersection-all30}
\label{tab:taskbench-intersection-subset22}
\begingroup\footnotesize
\setlength{\tabcolsep}{3pt}
\begin{tabular*}{\linewidth}{@{\extracolsep{\fill}}lrrrrrr@{}}
\toprule
 & \multicolumn{3}{c}{$n=6$} & \multicolumn{3}{c}{$n=24$}\\
\cmidrule(lr){2-4}\cmidrule(lr){5-7}
Method & Unseen & $\Delta$ & AUROC & Unseen & $\Delta$ & AUROC\\
\midrule
\multicolumn{7}{@{}l}{\textit{(a) All 30 workflows}}\\
RPOS & $0.5529$ & $-0.1730$ & $0.9967$ & $0.6174$ & $-0.1920$ & $0.9950$ \\
RPOS, $\kappa=0$ & $0.5538$ & $-0.1665$ & $0.9965$ & $0.6104$ & $-0.1808$ & $0.9931$ \\
Intersection+RFS & $0.6466$ & $-0.2220$ & $0.9915$ & $0.6276$ & $-0.1889$ & $0.9949$ \\
Intersection+RFS, $\kappa=0$ & $0.6347$ & $-0.2132$ & $0.9558$ & $0.6171$ & $-0.1797$ & $0.9592$ \\
Total-order RFS & $2.3051$ & $0.7978$ & $0.9669$ & $2.3133$ & $0.7942$ & $0.7231$ \\
CompILE-CPA+SM & $1.5358$ & $-0.1859$ & $0.8535$ & $1.5143$ & $-0.1529$ & $0.8926$ \\
SEQ-HSMM & $1.3468$ & $-0.0314$ & $0.9337$ & $1.3660$ & $-0.1035$ & $0.9476$ \\
Bigram & $1.3541$ & $-0.0771$ & $0.8127$ & $1.5262$ & $-0.1529$ & $0.8646$ \\
IID & $1.5295$ & $0.0000$ & $0.5000$ & $1.4884$ & $0.0000$ & $0.5000$ \\
Intersection violation score & -- & -- & $0.9870$ & -- & -- & $0.9906$ \\
\midrule
\multicolumn{7}{@{}l}{\textit{(b) Fixed 22-workflow subset}}\\
RPOS & $0.4802$ & $-0.2129$ & $1.0000$ & $0.4521$ & $-0.3187$ & $1.0000$ \\
RPOS, $\kappa=0$ & $0.4805$ & $-0.2096$ & $1.0000$ & $0.4523$ & $-0.3030$ & $1.0000$ \\
Intersection+RFS & $0.4611$ & $-0.3737$ & $1.0000$ & $0.4520$ & $-0.3271$ & $1.0000$ \\
Intersection+RFS, $\kappa=0$ & $0.4610$ & $-0.3565$ & $1.0000$ & $0.4522$ & $-0.3096$ & $1.0000$ \\
Total-order RFS & $2.3027$ & $0.6042$ & $0.9679$ & $2.2990$ & $0.5977$ & $0.6723$ \\
CompILE-CPA+SM & $1.5179$ & $-0.2188$ & $0.9574$ & $1.5075$ & $-0.1805$ & $0.9437$ \\
SEQ-HSMM & $1.3470$ & $-0.0324$ & $0.9804$ & $1.3645$ & $-0.1109$ & $0.9817$ \\
Bigram & $1.3765$ & $-0.0829$ & $0.8468$ & $1.5627$ & $-0.1785$ & $0.9147$ \\
IID & $1.5099$ & $0.0000$ & $0.5000$ & $1.4690$ & $0.0000$ & $0.5000$ \\
Intersection violation score & -- & -- & $1.0000$ & -- & -- & $1.0000$ \\
\bottomrule
\end{tabular*}
\endgroup
\end{table}

Although both selected pairs have two-way coverage, unselected pairs
introduce unseen orientations in eight workflows at $n=6$ and seven at
$n=24$. The fixed 22-workflow subset requires every orientation needed
by unseen valid orders to appear in training at both budgets. Valid orders
then violate no intersection constraints, whereas invalid controls do;
intersection AUROC $1$ follows from this condition, not exact graph recovery.

Table~\ref{tab:taskbench-compositional-full} reports ordering results.
RPOS and intersection have identical point closures in all 60
workflow--budget cases: $13/30$ and $15/30$ are exact ($13/22$ and
$14/22$ on the subset). RPOS has lower mean unseen NLL on the full set,
but Intersection+RFS is better on the subset
(Table~\ref{tab:taskbench-intersection-contrasts}). Their full-set
unseen-minus-seen gap differences have intervals containing zero.
Thus, the advantage concerns predictive distributions, not point recovery
or compositional novelty specifically. RPOS still beats total-order and
sequence models on the subset; the no-invalidation ablation performs
similarly on this repeat-free task.

\subsection{Uncertainty and Additional Checks}
\label{app:taskbench-diagnostics}

RPOS uses four chains: 1,000 burn-in sweeps, thinning by five, and
two consecutive diagnostic passes or a 64,000-sweep cap. Passes
require rank-normalized $\widehat R\le1.01$, bulk ESS at least 400
for scalars and 200 for relations, and tail ESS at least 200.
Across RPOS and its ablation, 187/192 recurrent fits and 119/120
ordering fits pass; all are included. Identical constant summaries are
excluded from numerical gates but do not establish mixing. Predictions
are finite-run estimates. Pointwise $95\%$ intervals use 10,000 paired
workflow-bootstrap resamples, not chains or draws, and exclude MCMC,
optimization, and data-regeneration uncertainty.
% Bootstrap seeds: 2026090803 (recurrent), 2026091605 (30 workflows),
% 2026091606 (fixed 22-workflow subset).

\begin{table}[tbp]
\centering
\caption{\textbf{RPOS minus Intersection+RFS NLL.}
Negative differences favor RPOS; intervals are paired $95\%$
workflow-bootstrap intervals conditional on fits and evaluation data.}
\label{tab:taskbench-intersection-contrasts}
\begingroup\footnotesize
\setlength{\tabcolsep}{3pt}
\begin{tabular*}{\linewidth}{@{\extracolsep{\fill}}lllrrr@{}}
\toprule
Study (workflows) & $n$ & Condition & Difference & Lower & Upper\\
\midrule
Main, 48 & 6 & Normal & $0.025198$ & $0.018104$ & $0.033160$ \\
Main, 48 & 6 & Benign repeat & $0.009366$ & $0.005510$ & $0.014126$ \\
Main, 48 & 6 & Repair & $0.010591$ & $0.007085$ & $0.014452$ \\
Main, 48 & 24 & Normal & $-0.000017$ & $-0.000110$ & $0.000071$ \\
Main, 48 & 24 & Benign repeat & $0.000048$ & $-0.000005$ & $0.000114$ \\
Main, 48 & 24 & Repair & $0.000031$ & $-0.000043$ & $0.000102$ \\
\midrule
Composition, 30 & 6 & Unseen NLL & $-0.093765$ & $-0.172078$ & $-0.025805$ \\
Composition, 30 & 24 & Unseen NLL & $-0.010216$ & $-0.018586$ & $-0.003487$ \\
Sensitivity, 22 & 6 & Unseen NLL & $0.019174$ & $0.013327$ & $0.025405$ \\
Sensitivity, 22 & 24 & Unseen NLL & $0.000089$ & $0.000031$ & $0.000154$ \\
\bottomrule
\end{tabular*}
\endgroup
\end{table}

\paragraph{Repair-timing follow-up.}
\label{app:taskbench-repair-information-results}
Specified after the main results but before new fitting, this study uses
six repair traces per workflow. A counting dynamic program uniformly
samples benign controls matching action counts and first-occurrence order;
normal controls execute that order once. RPOS and its ablation recover
48 and 48 closures on normal traces, 43 and 48 on benign traces, and
46 and 47 on repairs. RPOS's
repair-minus-benign recovery gain is $0.0625$ ($95\%$ interval
$[0,0.1458]$); subtracting the ablation gain gives $0.0833$
($[0.0208,0.1667]$). The primary interval includes zero; the interaction does not establish
better absolute recovery. All 288 fits are included, with 277 passing
diagnostics. Three of four interaction-contributing workflows have
unresolved exploration. This tests timing, not held-out prediction.

\section{Retail Evaluation}
\label{app:retail-results}

\subsection{Data, Fitting, and Prediction}
\label{app:retail-evaluation}

The task-disjoint split contains 372 training traces from 93 tasks
and 64 development traces from 16 tasks. Twenty additional traces
from five tasks are scored with frozen training-only fits, without
test-based selection or refitting. The modelling export contains
7,085 occurrences over 24 CPA labels. It combines v0.5/v1.0
annotations with unchanged definitions, retains one annotation stream
per trace, preserves occurrence order and multiplicity, and includes
only \texttt{MATCH\_EXISTING} records. The export and split are
identified by \texttt{MCMC\_INPUT\_MANIFEST.json} and
\texttt{MAIN\_TABLE\_SPLIT.json}. Since 27 development traces
contributed to vocabulary development or auditing, development
scores are internal comparisons.

RPOS uses all 24 actions in each skill, $d=4$, widths 2--12,
$\delta_B=0.15$, and fixed execution parameters
$(\beta,\omega,\lambda_{\mathrm{rep}},\lambda_{\mathrm{back}},\epsilon)
=(1.5,\operatorname{logit}(0.85),0.8,0.25,0.02)$.
Gaussian utility rows condition on $\rho$, whose prior has
$\mathrm{Beta}(1,1/6)$-density-weighted masses on 399 equally spaced
points in $[0.0025,0.9975]$. Initial and off-diagonal transition
probabilities have $\mathrm{Dirichlet}(1)$ priors, with $P_{kk}=0$.
Four chains per capacity run for 30,000 sweeps, discarding 3,000
and retaining every fifth draw. Each sequence baseline uses
three fits per capacity; computational budgets differ.

Prediction sums over labelled segmentations and retains the
length normalizer. Within each RPOS chain, complete-trace
probabilities are averaged before taking logarithms. NLL is
normalized by total CPA occurrences; means and SDs summarize
fit-level scores, retaining every evaluated fit.
RPOS's mean development NLL decreases from $1.821$ at $K=4$
to $1.737$ at $K=8$, while SEQ-HSMM and bigram have lower
final-test NLL (Table~\ref{tab:prediction}).

\begin{table}[t]
\centering
\small
\setlength{\tabcolsep}{4pt}
\caption{\textbf{Retail prediction.}
Length-conditioned NLL per CPA occurrence ($\downarrow$) on
64 development and 20 final-test traces. Parentheses give
across-fit SDs where reported; -- denotes an unreported score
or an inapplicable capacity.}
\label{tab:prediction}
\label{tab:retail-final-test}
\begin{tabular*}{\linewidth}{@{\extracolsep{\fill}}lcrr@{}}
\toprule
Method & $K$ & Development & Final test \\
\midrule
RPOS & 4 & $1.821$ ($0.024$) & $1.627$ \\
RPOS & 5 & $1.795$ ($0.021$) & $1.600$ ($0.043$) \\
RPOS & 6 & $1.790$ ($0.037$) & $1.615$ \\
RPOS & 8 & $1.737$ ($0.022$) & $1.590$ ($0.013$) \\
\midrule
SEQ-HSMM & 4 & $1.471$ ($0.015$) & -- \\
SEQ-HSMM & 5 & $1.466$ ($0.008$) & $1.305$ ($0.025$) \\
SEQ-HSMM & 6 & $1.460$ ($0.004$) & -- \\
SEQ-HSMM & 8 & $1.473$ ($0.004$) & -- \\
\midrule
CompILE-CPA+SM & 4 & $1.833$ ($0.166$) & $1.629$ ($0.167$) \\
CompILE-CPA+SM & 5 & $1.781$ ($0.169$) & $1.658$ ($0.249$) \\
CompILE-CPA+SM & 6 & $1.787$ ($0.082$) & -- \\
CompILE-CPA+SM & 8 & $1.861$ ($0.122$) & -- \\
Bigram & -- & -- & $\mathbf{1.303}$ \\
\bottomrule
\end{tabular*}
\end{table}

\subsection{Learned Libraries and Structural Analysis}
\label{app:retail-structure}

\begin{figure}[t]
\centering
\includegraphics[width=\linewidth]{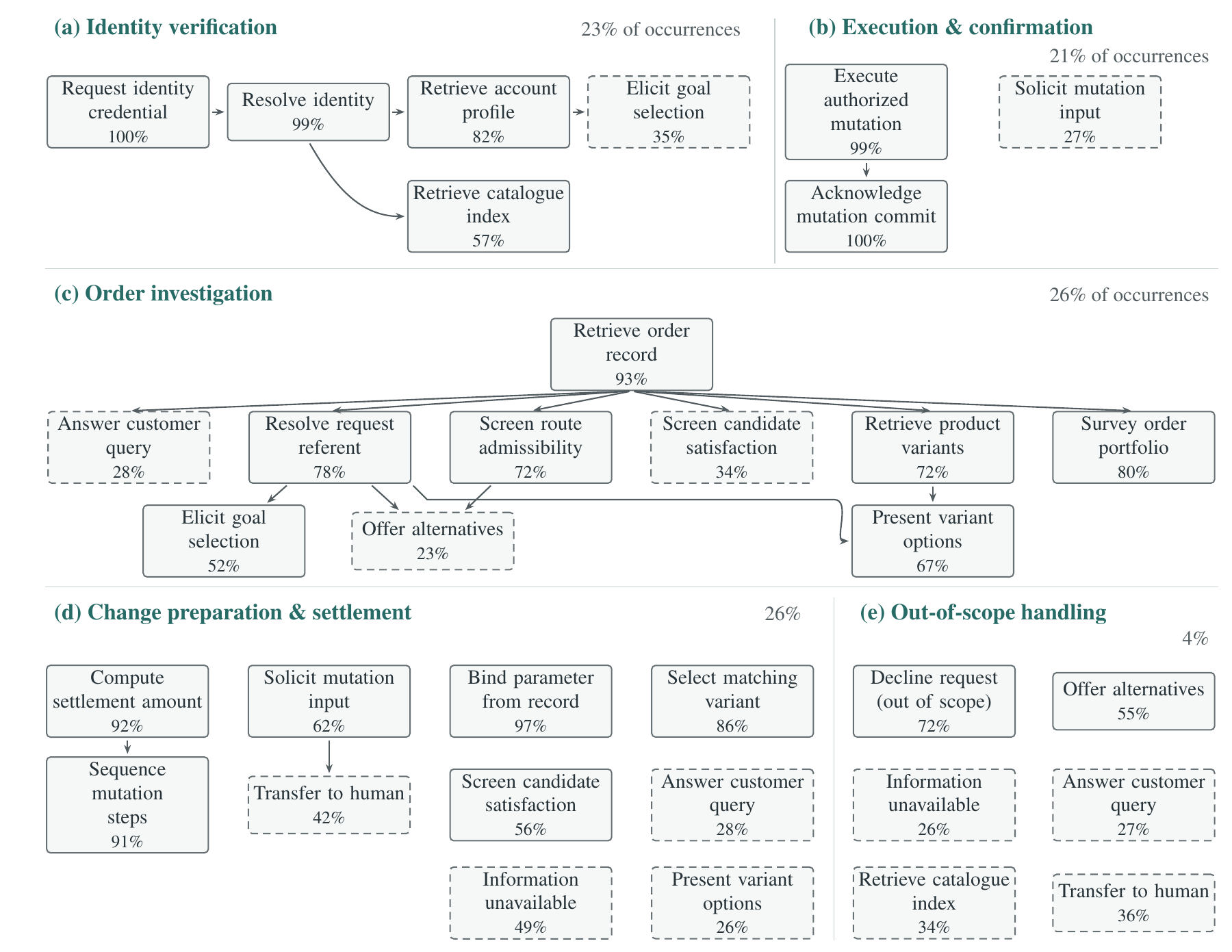}
\caption{\textbf{A learned Retail skill library.}
Training-only s102 fit ($K=5$), selected and named post hoc.
Nodes show action-specific responsibility shares
($\geq20\%$; dashed below $50\%$); headings give total skill usage.
Arrows are transitively reduced after thresholding within-run
relation frequencies at $0.70$. Missing arrows do not establish
independence.}
\label{fig:retail-skills}
\end{figure}

\begin{figure}[t]
\centering
\includegraphics[width=\linewidth]{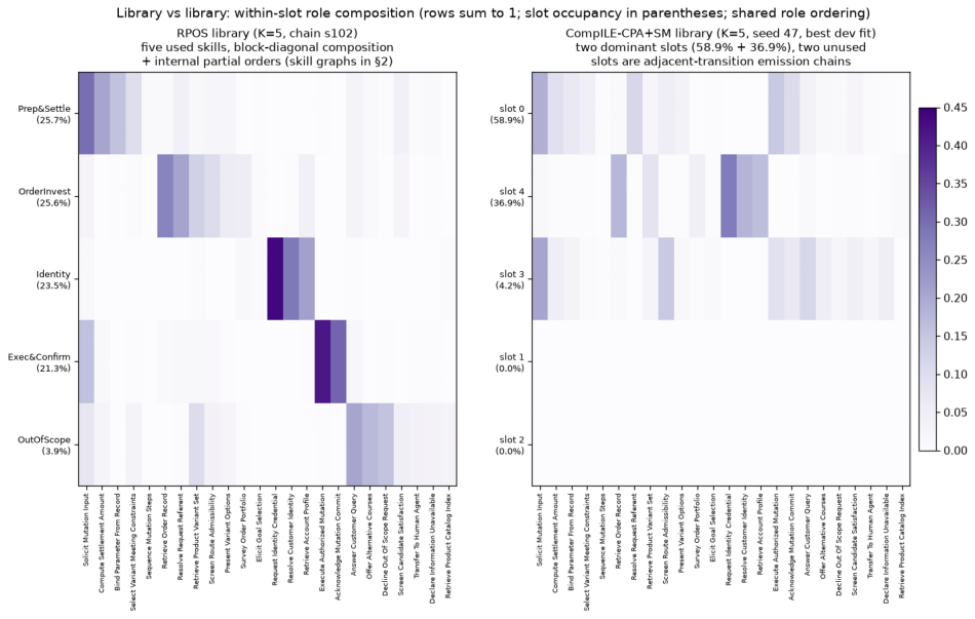}
\caption{\textbf{Action composition within skills.}
RPOS (seed 102) and CompILE-CPA+SM (seed 47), both at $K=5$.
Columns share the same CPA order; nonempty rows sum to one,
and row labels give occurrence shares. Fits were selected for
illustration; CompILE's best development fit is shown.
Matrices summarize assignments, not RPOS emission parameters.}
\label{fig:retail-composition}
\label{fig:compile-evidence}
\end{figure}

Figure~\ref{fig:retail-skills} shows the five explicit partial-order
skills from training-only fit s102. This illustration uses all five
skills, whereas the displayed CompILE-CPA+SM fit assigns $95.8\%$
of occurrences to two codes (Figure~\ref{fig:retail-composition}).
Across 12 CompILE fits, the two most-used codes account for at
least $92\%$ of occurrences in 11. These comparisons describe
learned assignments, not agreement with reference skill labels.

\paragraph{Empirical ordering.}
\label{app:retail-ordering}
For 100 training-reference pairs with at least $90\%$ directional
consistency and 60 co-occurring traces, generated-sequence
first-occurrence agreement is 87--97 pairs for RPOS (mean 91),
86 for bigram, 71--88 for SEQ-HSMM, and 68--88 for CompILE-CPA+SM,
under common length conditioning. These are empirical regularities,
not gold dependencies; no reliable cross-model advantage is established.

\paragraph{Sampling diagnostics.}
\label{app:retail-k5-diagnostics}
For the four $K=5$ runs over sweeps 20,005--30,000, split-$\widehat R$
compares the two halves of each run. Initial-skill entropy has
$\widehat R=1.000$--$1.001$, but training likelihood has
$\widehat R=1.020$--$1.939$ and the comparable-pair fraction reaches
$1.522$. Structural summaries also differ across seeds; the results
remain finite-run estimates rather than calibrated structural
uncertainty. This diagnostic window is separate from the predictive
sampling window.

\subsection{Source-Library Reuse and Adaptation}
\label{app:retail-five-task-adaptation}

A post-hoc follow-up reuses the 20 previously evaluated test traces.
Each of five tasks supplies trial 0 as support and trials 1--3 as
queries. All four $K=5$, $d=4$ source chains are included.
\textsc{Shared} fixes the source library $(U,\rho)$ and adapts
only $(\pi,P)$; \textsc{Support-only} learns all four quantities
from the same support trace without source-trained parameters.
\textsc{Frozen} leaves the source model unchanged. Query traces
are used only for scoring.

After 20 composition updates, \textsc{Shared} improves query NLL
on every task over both support-only budgets, with mean gains
of $0.6203$ and $0.4987$ nats per occurrence
(Table~\ref{tab:retail-sealed-adaptation}). However,
\textsc{Frozen} predicts better than \textsc{Shared} on every task;
200 updates do not reverse this ordering. Thus, source training
helps under the tested budgets, but composition adaptation adds
no predictive benefit. All three adapted sequence baselines have
lower query NLL than RPOS \textsc{Shared}.

\begin{table}[t]
\centering
\small
\setlength{\tabcolsep}{4pt}
\caption{\textbf{Reuse and adaptation on five Retail tasks.}
Length-conditioned query NLL per CPA occurrence ($\downarrow$),
averaged over fits within tasks and then equally across tasks.
\textsc{Frozen}/\textsc{Shared} use four RPOS source chains;
\textsc{Support-only} and each learned baseline use three fits.
Target-fitting budgets are not compute-matched.}
\label{tab:retail-sealed-adaptation}
\begin{tabular*}{\linewidth}{@{\extracolsep{\fill}}llr@{}}
\toprule
Method / setting & Target-task fitting & Query NLL \\
\midrule
RPOS \textsc{Frozen} & None & $1.5920$ \\
RPOS \textsc{Shared} & 20 composition updates & $1.7798$ \\
RPOS \textsc{Shared} & 200 composition updates & $1.7749$ \\
RPOS \textsc{Support-only} & 2,000 sweeps & $2.4001$ \\
RPOS \textsc{Support-only} & 10,000 sweeps & $2.2785$ \\
\midrule
SEQ-HSMM \textsc{Shared} & One expected-count update & $1.3698$ \\
CompILE-CPA+SM \textsc{Shared} & Inferred-path composition & $1.7283$ \\
Bigram \textsc{Shared} & $0.9$ source + $0.1$ support & $\mathbf{1.2933}$ \\
\bottomrule
\end{tabular*}
\end{table}

\section{Computational Efficiency}
\label{sec:efficiency}

We reduce the cost of semi-Markov path calculations and recurrent
block-likelihood evaluation without approximating the likelihood,
subsampling traces, lowering numerical precision, or restricting
the stated duration support. Implementation optimizations are
checked against a frozen reference. Changes to the frequency of
structural updates are reported separately, since they alter the
sampling schedule rather than merely its implementation.

\subsection{Algorithmic Reductions in the Forward Pass}
\label{sec:efficiency-forward}

For $N$ traces of length $J$, maximum segment width $D$, and $K$
skills, direct evaluation of the forward recursion with precomputed
block scores costs $O(NJDK^2)$. The sum over predecessor skills
depends on the preceding boundary but not on the next block's
ending position. We therefore compute
\begin{equation}
  I_n(a,k)
  =
  \operatorname{logsumexp}_{h=1}^{K}
  \left[
    \log\alpha_n(a,h)+\log P_{hk}
  \right],
  \qquad 1\leq a<J_n,
  \label{eq:efficiency-predecessor}
\end{equation}
once for each interior boundary $a$ and successor skill $k$,
and reuse it for every legal block starting at $a+1$.
Blocks starting at the beginning of the trace instead use
$\log\pi_k$.

This factorization reduces the forward-pass cost to
$O(NJK^2+NJDK)$ without removing paths or changing their weights.
For unequal trace lengths, the cost is
$O\!\left(\sum_{n=1}^{N}J_n(K^2+DK)\right)$.
These bounds exclude block-likelihood construction and the
remaining work required by structural proposals.

Additional optimizations batch equal-length traces, inline the
frequently evaluated log-sum-exp reduction, and reuse emission
tables when their inputs are unchanged. Batched results are
returned to the original trace order before backward sampling,
preserving the order in which random numbers are consumed.

\subsection{Compiled Likelihood Kernel}
\label{sec:efficiency-native}

Recurrent block replay is implemented as a C99 function called
through \texttt{ctypes}. For $B$ blocks of width $w$ with $m$
supported actions, four action-sized scratch buffers replace the
reference implementation's $(B,w,m)$ feature tensors and
$(B,m,m)$ predecessor temporary. The kernel is compiled with
\texttt{-O3}, \texttt{-fno-fast-math}, and
\texttt{-ffp-contract=off}. Source and shared-library hashes
are checked against a build receipt to detect stale binaries.
Each candidate is evaluated under its own proposed parameters;
the Metropolis--Hastings (MH) acceptance calculation is unchanged.

\subsection{Update Scheduling and Cache Scope}
\label{sec:efficiency-collapsed}

Path-marginal structural proposals integrate over segmentations
and skill assignments rather than condition on a single stored
path. After every such attempt, accepted or rejected,
forward-filtering backward-sampling (FFBS) immediately refreshes
the explicit paths before any subsequent path-conditioned update.
The update cadence controls how often this complete transition
is applied; it does not omit the conditional refresh.

Emission-table reconstruction is skill-local. When only a row of
$U_k$ changes, the affected block scores belong to skill $k$;
scores for the other $K-1$ skills remain reusable if their inputs
are unchanged. A runtime assertion checks this cache-invalidation
rule. The forward recursion must still account for the complete
library, since its normalizer couples all skills through
alternative labelled paths. No separate runtime gain is attributed
to skill-local reuse.

Cache keys must identify the scoring context of the cached
quantity. In the historical oracle-conditional setting, a
$(\text{skill},\text{canonical order})$ key is sufficient because
the remaining inputs are fixed. It is not a general-purpose key
for the corpus normalizer, which also depends on the other skill
structures, execution parameters, and composition probabilities.

\subsection{Structural-Update Cost and Memory}
\label{sec:efficiency-measured}

\paragraph{Update costs.}
At the controlled synthetic operating point, separately timed
candidate-table reconstruction takes $33.84$\,s, compared with
$32.77$\,s for a \textsc{Full-Cond} structural sweep.
These comparable durations indicate that candidate-score
construction is a major computational cost. Because the
measurements were obtained separately, their ratio is not a
within-sweep percentage attribution.

With a structural-update cadence of one sweep in ten, the
recorded amortised \textsc{Full-Marg}/\textsc{Full-Cond} runtime
ratio is $1.044$. Its denominator is the corresponding amortised
\textsc{Full-Cond} runtime, not the time of an ordinary plain sweep.
A separate historical path-marginal utility-update audit reports
$8$--$15\%$ additional cost when inserting a marginal proposal
every $5$--$10$ sweeps, and approximately $11\times$ the cost when
using the marginal kernel as a complete replacement for the
conditional kernel. These measurements use different configurations
and comparison baselines; they are not combined into a single
speedup.

\paragraph{Memory.}
Candidate scores are stored in dense $(J,J+1,K)$ arrays per trace.
The implemented storage therefore requires $O(NJ^2K)$ memory for
equal-length traces, despite the duration restriction.
Storing only legal segment widths would reduce this requirement
to $O(NJDK)$, but this banded layout is not implemented in the
audited code and is not claimed as a measured improvement.

\section{Differentiable Fitting and Strict Projection}
\label{app:differentiable-extension}
\label{app:differentiable-fitting}

We evaluate a post-hoc gradient-based alternative to structural MCMC,
retaining exact summation over skill boundaries and assignments.

\subsection{Relaxation and Prediction}
\label{app:differentiable-model}

For distinct actions $i,j$ in skill $k$, we replace the precedence
indicator by
\begin{equation}
  D^{(k)}_{ij}=\sigma\!\left(
  -\gamma\tau\log\sum_{r=1}^{d}
  \exp\!\left[-\frac{U^{(k)}_{ir}-U^{(k)}_{jr}}{\tau}\right]
  \right),\qquad D^{(k)}_{ii}=0.
  \label{eq:diff-app-precedence}
\end{equation}
Here $\sigma$ is logistic, $\tau>0$ smooths the minimum coordinate
margin, and $\gamma>0$ controls sharpness. These strengths enter the
execution model; they are not posterior edge probabilities.
Suppressing $k$, let $v$ denote output validity. The relaxed features are
\begin{align}
  F_j(v)&=\prod_i[1-D_{ij}(1-v_i)], &
  R_j(v)&=\sum_iD_{ji}(1-v_i), &
  B_j(v)&=\kappa\sum_iD_{ji}v_i,
  \label{eq:diff-app-features}
\end{align}
where $\kappa=\sigma(\omega)$. We use log weights
$\ell_j=\log F_j+\beta\log(1+R_j)
-\lambda_{\mathrm{rep}}v_j-\lambda_{\mathrm{back}}B_j$
and probabilities
$\widetilde p(j\mid v,k)=(1-\epsilon)\operatorname{softmax}(\ell)_j
+\epsilon/m_k$.
Each block starts at $v=0$; observing $c$ sets $v'_c=1$ and
$v'_j=v_j(1-\kappa D_{cj})$ for $j\ne c$.

We maximize normalized training log likelihood plus parameter log
priors, differentiating through the semi-Markov recursion. The loss
is divided by the training occurrence count. We use full-batch Adam
with learning rate $0.03$ for 30 updates and $0.01$ thereafter,
clipping the gradient norm at 5. Evaluation uses
$p_\nu(x^{(n)}\mid J_n,\widehat\Theta)
=Z_{n,\nu}(\widehat\Theta)/C_{J_n}(\delta_B)$,
for $\nu\in\{\mathrm{soft},\mathrm{hard}\}$, with NLL divided
by total action occurrences.
Strict projection replaces $D$ by the coordinate-dominance orders
$H_k=h(U_k)$, without refitting, and recomputes the path sum.
This is not a threshold at $D_{ij}=0.5$.

\subsection{Synthetic Recovery and Prediction}
\label{app:differentiable-synthetic}

The confirmatory and full-recurrent corpora each contain 100 training
and 45 held-out traces from three skills over five actions
($d=2$, $\rho=0.5$, widths 3--12).
The former fixes
$(\beta,\kappa,\lambda_{\mathrm{rep}},\lambda_{\mathrm{back}})
=(1.5,0.85,0.8,0.25)$; the latter additionally optimizes
$(\beta,\omega,\lambda_{\mathrm{rep}},\lambda_{\mathrm{back}})$.
Four matched starts compare fixed $(\tau,\gamma)=(0.1,5)$ with
continuation through $(0.5,1)$, $(0.25,2)$, and $(0.1,5)$ over
$20\%$, $20\%$, and $60\%$ of the budget. Fits stop at 6,000
updates or 900 seconds; schedule progress is the larger fraction
of these two budgets consumed. Checkpoints are selected by the
final-target training objective, not held-out performance.

Continuation recovers the generating library after strict projection
in all four starts on both corpora
(Table~\ref{tab:diff-point-prediction}). On the full-recurrent
corpus, it improves exact recovery from $2/4$ to $4/4$ and lowers
soft held-out NLL from $1.3266$ to $1.3176$.

\begin{table}[t]
\centering
\small
\setlength{\tabcolsep}{3pt}
\caption{\textbf{Differentiable synthetic results.}
Held-out NLL per occurrence, reported as means (sample SDs) over
four starts. Exact is the number of projected libraries matching
truth up to skill-label permutation. Projection receives no refitting;
$0.0000$ denotes an SD below $5\times10^{-5}$.}
\label{tab:diff-point-prediction}
\begin{tabular*}{\linewidth}{@{\extracolsep{\fill}}llrrc@{}}
\toprule
Corpus & Schedule & Soft NLL & Projected NLL & Exact /4 \\
\midrule
Confirmatory & Fixed
& $1.4600$ ($0.0015$) & $1.4584$ ($0.0001$) & 4 \\
Confirmatory & Continuation
& $1.4603$ ($0.0006$) & $1.4585$ ($0.0001$) & 4 \\
Full recurrent & Fixed
& $1.3266$ ($0.0104$) & $1.3276$ ($0.0155$) & 2 \\
Full recurrent & Continuation
& $1.3176$ ($0.0000$) & $1.3142$ ($0.0000$) & 4 \\
\bottomrule
\end{tabular*}
\end{table}

Confirmatory continuation averages $12.8$ minutes per fit and
achieves soft NLL $1.4603$, compared with $1.4591$ for the historical
four-chain MCMC predictive mixture. The historical runtime is
$3.24$ hours per chain, but different timing scopes and unverified
hardware equivalence preclude a matched-speedup claim.
The MCMC mixture uses 1,000 selected draws from each of four
150,000-sweep chains, with 50,000 warm-up sweeps and thinning by five
before predictive subsampling. Historical NLLs include $C_J$;
point-fit means average losses rather than probabilities.

\subsection{Retail Fits and Strict Projection}
\label{app:retail-differentiable-projection}
\label{app:retail-differentiable}

We use the same 372 training and 64 internal-development traces as
the Retail capacity scan, with 24 actions and four starts at each
$K\in\{4,5,6,8\}$. Fits optimize $(U,\pi,P)$ at $d=4$ with
widths 2--12 and the same fixed execution parameters as the
confirmatory study. The coordinate prior sums out $\rho$ over
399 equally spaced points in $[0.0025,0.9975]$, with masses
proportional to the $\mathrm{Beta}(1,1/6)$ density. Each fit uses
30,000 updates with $(\tau,\gamma)=(0.25,2),(0.1,5),(0.05,10)$
over successive $20\%$, $20\%$, and $60\%$ stages. Evaluation
uses the terminal checkpoint; all 16 starts are retained.

Two local relations recur in every fitted library: requesting
identity credentials before resolving identity, and executing an
authorized mutation before acknowledging its commit. Each is
examined in the skill most responsible for its source action,
with both actions meeting the $20\%$ display threshold.
These are reproducible fitted patterns, not verified Retail
structure recovery.

\begin{table}[t]
\centering
\small
\setlength{\tabcolsep}{4pt}
\caption{\textbf{Retail prediction and strict projection.}
Internal-development NLL per occurrence; means (sample SDs) across
four fits per capacity. Soft and projected predictions use the same
fitted parameters. MCMC averages probabilities within each chain
before computing its NLL.}
\label{tab:retail-projection-summary}
\label{tab:retail-differentiable-projection}
\begin{tabular*}{\linewidth}{@{\extracolsep{\fill}}crrr@{}}
\toprule
$K$ & Soft & Strict projection & MCMC mixture \\
\midrule
4 & $1.8053$ ($0.0157$) & $2.0454$ ($0.2288$) & $1.8210$ ($0.0237$) \\
5 & $1.8191$ ($0.0225$) & $2.2698$ ($0.2426$) & $1.7949$ ($0.0209$) \\
6 & $1.8309$ ($0.0296$) & $2.1688$ ($0.2346$) & $1.7900$ ($0.0369$) \\
8 & $1.8382$ ($0.0529$) & $2.1720$ ($0.1328$) & $1.7366$ ($0.0217$) \\
\bottomrule
\end{tabular*}
\end{table}

Soft prediction is competitive at $K=4$
(Table~\ref{tab:retail-projection-summary}). Strict projection
without refitting increases NLL in all 16 fits; at $K=5$, the mean
rises from $1.8191$ to $2.2698$. Thus, the soft model's predictive
performance does not automatically carry over to its projected
partial-order library.
\section{Downstream Execution and Scheduling}
\label{app:downstream-execution}

\subsection{Online Model Use and Task Quality}

We compare a stepwise agent ($N$) with the partial-order execution
system ($G$) on 120 paired synthetic Retail tasks from 23 known
business families. Both use \texttt{qwen3.8-flash}, identical requests
and tools, and separate copies of the same initial environment.
$G$ combines the learned \texttt{K5\_s102} library with 14 prepared
API templates, business-stage prerequisites, and policy checks.
It uses the model for slot extraction, user updates, and fallback,
rather than selecting every action through model reasoning.
The library and controller are frozen before fresh task parameters
are generated; expected outcomes remain private to the evaluator.
This comparison evaluates the integrated system, not the learned
relations alone.

Strict success requires correct outcomes and reporting,
authentication, policy compliance, required evidence and user-event
exposure, and no execution failure. All episodes and online calls
are included; offline preparation is excluded.

\begin{table}[t]
\centering
\small
\setlength{\tabcolsep}{5pt}
\caption{\textbf{Primary execution results.}
120 paired tasks using frozen candidate A. Costs are estimates
under archived prices, not verified invoices.}
\label{tab:ng-primary}
\begin{tabular*}{\linewidth}{@{\extracolsep{\fill}}lrr@{}}
\toprule
Metric & $N$: stepwise & $G$: executor \\
\midrule
Strict successes & $103/120$ & $120/120$ \\
Business completions & $119/120$ & $120/120$ \\
Episodes with policy violations & $6$ & $0$ \\
Model requests & $986$ & $160$ \\
Input + output tokens & $2{,}772{,}594$ & $361{,}204$ \\
Estimated cost, no cache discount (CNY) & $2.422430$ & $0.392743$ \\
Estimated cost, recorded cache discount (CNY) & $1.095095$ & $0.261390$ \\
\bottomrule
\end{tabular*}
\end{table}

$G$ reduces online tokens by $86.97\%$ and requests by $83.77\%$
(Table~\ref{tab:ng-primary}). Its 160 calls comprise 120 initial
extractions, 27 updates, and 13 fallback requests; 91 of 93
no-update tasks succeed with one call. Of $N$'s 17 strict failures,
12 involve final-answer checks, six policy violations, and one
the business outcome; categories overlap.

Ten thousand paired bootstrap resamples within business families
give a $95\%$ interval of $[0.1111,0.1513]$ for the ratio of
total tokens $G/N$. No pair has $N$ succeed while $G$ fails.
Under independent parameter draws, the one-sided $95\%$ upper
bound on this harmful-discordance probability is $2.47\%$,
satisfying the prespecified five-percentage-point non-inferiority
criterion for the evaluated family mixture.

\paragraph{Supporting rechecks.}
On the same 120 tasks with \texttt{qwen3.8-max}, $G$ achieves
$120/120$ strict successes versus $113/120$ for $N$, with
$87.76\%$ fewer tokens. A Flash repeat gives $119/120$ versus
$103/120$; provider errors leave some usage unknown, so no complete
efficiency ratio is reported. These rechecks are not independent
task samples and are not pooled with the primary result.
Complete supporting and diagnostic results remain in the
accompanying experiment report.

\subsection{Reproducibility}
The accompanying package exports 1,341 N/G records across EXP-0016--EXP-0027,
including three zero-request startup records, with the actual code snapshot
for every run. The offline audit reconciles 6,444 request receipts to the
ledger; all 1,146 primary receipts additionally match the stored provider
responses. Stored actions, tool outputs, and assessment details from all
844 N/G episodes in EXP-0024--EXP-0027 replay against their corresponding
frozen environments. Reproduction verifies archived observations; it does
not generate fresh model responses. Source hashes, per-task data, failure
checks, family tables, and figure-generation code accompany the report.

\subsection{Illustrative Parallel Scheduling}
\label{app:retail-dag-latency}

\begin{figure}[t]
\centering
\includegraphics[width=\linewidth]{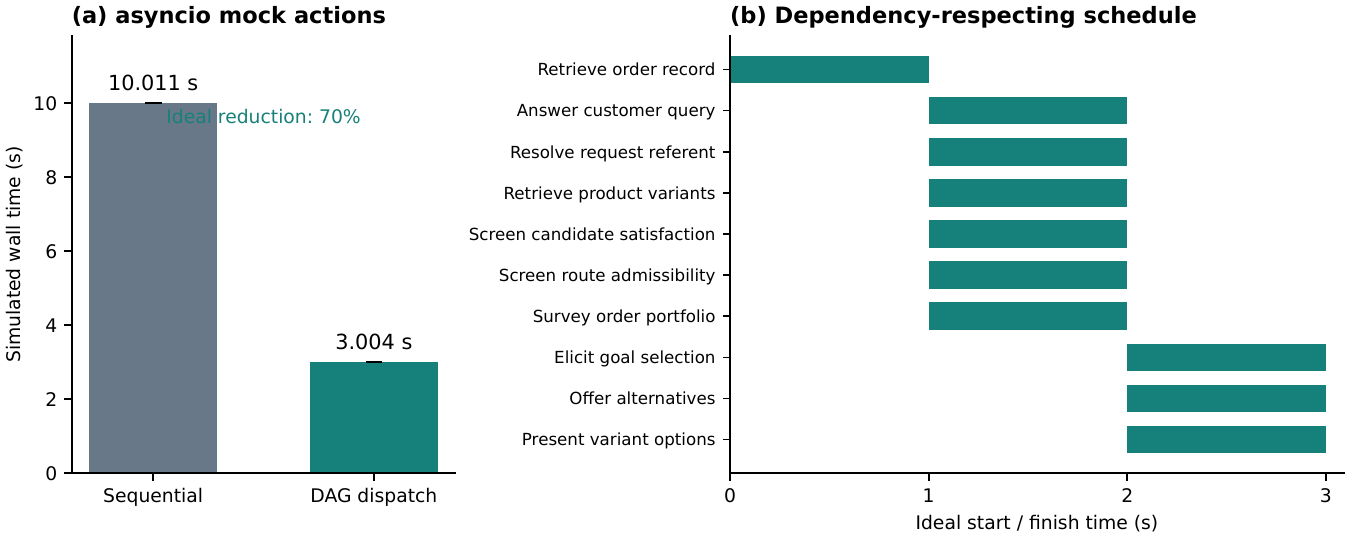}
\caption{\textbf{Parallel scheduling with one-second mock jobs.}
(a) Mean wall time over three paired repetitions; whiskers show
observed ranges. (b) Ideal schedule respecting all displayed
predecessors without a worker cap.}
\label{fig:retail-dag-latency}
\end{figure}

The displayed Order Investigation graph from fit s102 contains
ten nodes and eleven edges, with a three-step critical path.
For ten required one-second mock jobs, dependency-respecting
parallel dispatch reduces mean completion time from $10.011$\,s
to $3.004$\,s over three paired repetitions: approximately
$70\%$ less time ($3.33\times$ speedup;
Figure~\ref{fig:retail-dag-latency}). Both schedules execute all ten
jobs and respect the displayed dependencies. Jobs use
\texttt{asyncio.sleep(1.0)} with sufficient concurrency and no
additional execution constraints; this measures mock-job latency,
not live API latency or a reduction in total work.

\end{document}